\documentclass{article} 
\usepackage{iclr2027_conference,times}

\usepackage{amsmath,amsfonts,bm}

\def\eqref#1{equation~\ref{#1}}

\def\1{\bm{1}}

\DeclareMathAlphabet{\mathsfit}{\encodingdefault}{\sfdefault}{m}{sl}
\SetMathAlphabet{\mathsfit}{bold}{\encodingdefault}{\sfdefault}{bx}{n}

\usepackage{hyperref}
\usepackage{url}
\usepackage{multirow} 
\usepackage{array}
\usepackage{booktabs}
\usepackage{graphicx}
\usepackage{wrapfig}
\usepackage{algorithm}
\usepackage{algpseudocode}

\usepackage{threeparttable}
\usepackage{color}
\usepackage{listings}

\usepackage[most]{tcolorbox}
\usepackage{listings}
\usepackage{xcolor}

\newtcblisting{promptbox}[1][]{
    enhanced,
    breakable,
    colback=gray!3,
    colframe=gray!55,
    boxrule=0.6pt,
    arc=1.5mm,
    left=2mm,
    right=2mm,
    top=1.5mm,
    bottom=1.5mm,
    before skip=7pt,
    after skip=9pt,
    listing only,
    listing options={
        basicstyle=\ttfamily\footnotesize,
        breaklines=true,
        columns=fullflexible,
        keepspaces=true,
        showstringspaces=false,
        aboveskip=0pt,
        belowskip=0pt
    },
    fonttitle=\bfseries\small,
    coltitle=black,
    attach boxed title to top left={
        xshift=2mm,
        yshift=-2mm
    },
    boxed title style={
        colback=white,
        colframe=gray!55,
        boxrule=0.6pt,
        arc=1mm
    },
    #1
}
\title{
SLM Reasons, LLM Advises: A Cost-Efficient Collaborative Reasoning Framework
}

\author{
Jawad Hossain$^{1}$,
Pin Yu Chen$^{2}$,
Chong Liu$^{1}$\thanks{Corresponding author: cliu24@albany.edu.}\\[1em]
$^{1}$University at Albany, State University of New York\\
$^{2}$IBM Research
}

\iclrfinalcopy
\begin{document}

\maketitle

\begin{abstract}
Deploying large language models (LLMs) for reasoning-intensive tasks presents a fundamental cost-accuracy trade-off: frontier models achieve strong performance but incur substantial inference costs, whereas small local models are inexpensive but less reliable. We introduce SRLA, a refinement framework in which a small language model (SLM) performs the primary reasoning and selectively seeks feedback from an LLM when its reasoning is likely to contain an error. SRLA determines when and where external guidance is needed using Chunk-level Guided Scoring (CGS), a lightweight adapter trained with direct preference optimization on chunk-level correctness preferences. At inference time, CGS evaluates intermediate reasoning without access to reference answers and identifies the least reliable portion of the solution. When the refinement gate is triggered, the LLM advisor receives the original problem, complete solver trajectory, and problematic chunk, and returns a structured diagnosis with targeted corrective feedback. The SLM uses this feedback to refine its solution, otherwise reasoning entirely locally. We evaluate SRLA on five mathematical reasoning and six code generation benchmarks using Qwen3.5-9B as the local solver and GPT-5.4 as the advisor. SRLA matches or exceeds standalone GPT-5.4 on the majority of benchmarks while reducing per-problem external API cost by up to 92\% on mathematical reasoning and 94\% on code generation. On several benchmarks, the advisor is invoked rarely, yielding negligible external API cost while preserving strong accuracy. These results demonstrate that selectively using frontier LLMs to diagnose and advise a capable local solver can achieve frontier-level reasoning performance at substantially lower external API cost.
\end{abstract}

\section{Introduction}
\label{sec:introduction}

Large language models (LLMs) have demonstrated strong capabilities on complex
reasoning tasks, including mathematical problem solving and code generation.
In particular, generating explicit intermediate reasoning steps can substantially
improve performance on multi-step problems \citep{wei2022chain}. However, strong
reasoning performance often comes with substantial inference cost. Frontier
models can solve difficult problems reliably, but repeatedly querying them at
scale can be expensive, whereas smaller language models (SLMs) are considerably
cheaper to deploy locally but remain less reliable on problems requiring long
reasoning chains, precise computation, or complex decisions.

This cost--capability trade-off has motivated approaches that selectively use
stronger models rather than invoking them for every query. LLM cascades such as
FrugalGPT \citep{chen2023frugalgpt} and learned routing approaches such as
RouteLLM \citep{ong2025routellm} dynamically choose between models of different
capabilities to reduce inference cost. In parallel, test-time refinement methods
have shown that an initial solution can often be improved through critique and
revision. Self-Refine \citep{madaan2023self}, Reflexion
\citep{shinn2023reflexion}, CRITIC \citep{gou2024critic}, and REFINER
\citep{paul2024refiner}, for example, use self-feedback, external feedback, tools,
or learned critics to improve generated outputs. Despite their effectiveness,
these approaches leave an important question unresolved: \emph{When is external
refinement actually necessary?}

Answering this question is particularly challenging when the decision must be
made by the inexpensive local model itself. An effective system should recognize
an unreliable reasoning trajectory without access to the reference answer,
without repeatedly querying a stronger model for verification, and without
introducing a verification procedure whose cost eliminates the benefit of local
inference. This creates a difficult self-assessment problem: the model responsible
for producing an incorrect solution must also provide enough evidence to identify
that its reasoning is unreliable.

\begin{figure}[t]
    \centering
    \includegraphics[width=\linewidth]{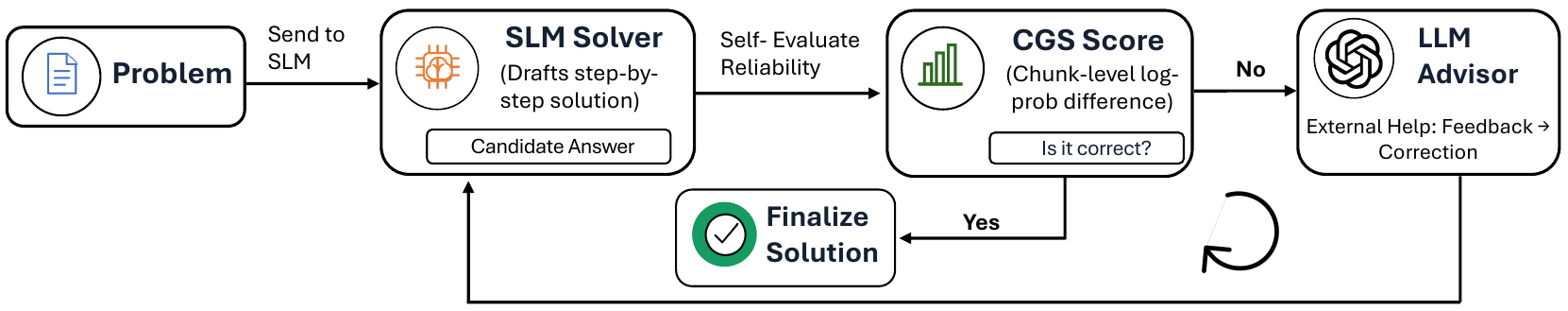}
    \caption{
    \textbf{Overview of SRLA.}
    An SLM first produces a candidate solution, which is evaluated locally using
    Chunk-level Guided Scoring (CGS). If the solution is sufficiently reliable, it
    is finalized locally. Otherwise, a frontier LLM advisor provides targeted
    corrective feedback, while the SLM produces the revised solution.
    }
    \label{fig:srla_teaser}
\end{figure}

We address this problem with \textbf{SRLA} (\underline{\textbf{S}}LM \underline{\textbf{R}}easons,
\underline{\textbf{L}}LM \underline{\textbf{A}}dvises), a selective refinement framework in which an SLM performs the primary reasoning while a frontier LLM is reserved for targeted intervention. Rather than routing a problem to a stronger model based only on the input, SRLA evaluates the reasoning trajectory produced by the SLM and determines whether external assistance is needed. As illustrated in Figure~\ref{fig:srla_teaser}, the SLM first generates a candidate solution, which is assessed locally using Chunk-level Guided Scoring (CGS). If the trajectory is considered sufficiently reliable, the solution is returned directly; otherwise, the frontier advisor is invoked to provide targeted corrective feedback.

CGS provides a chunk-level reliability signal learned through Direct Preference Optimization (DPO)~\citep{rafailov2023direct}. The local solver is first trained to self-correct failed reasoning using advisor-highlighted errors and targeted feedback, and is then preference-optimized to distinguish more reliable from less reliable reasoning chunks. At inference time, CGS is computed entirely locally and is used to decide whether the frontier advisor should be consulted. When external review is triggered, the advisor receives the original problem, the complete solver trajectory, and the lowest-scoring chunk as an additional localization cue. The advisor may inspect the full trajectory and identify an error anywhere in the solution; the highlighted chunk only guides attention toward the region of greatest concern. The resulting feedback is then used by the SLM to revise its own solution.

We evaluate SRLA across two reasoning-intensive domains using Qwen3.5-9B as the local solver and GPT-5.4 as the frontier advisor. Our evaluation covers five mathematical reasoning benchmarks (AIME 2024~\citep{aime24}, AIME 2025~\citep{aime25}, AIME 2026~\citep{aime26}, AMC23~\citep{mathai2023amc}, and MinervaMath~\citep{lewkowycz2022solving}) and six code-generation benchmarks (HumanEval \citep{chen2021evaluating}, MBPP \citep{austin2021program}, CodeContests \citep{li2022competition}, and the Easy, Medium, and Hard subsets of LeetCode \citep{xia2025leetcodedataset}. 

Our contributions are summarized as follows:

\begin{itemize}

    \item We introduce SRLA, a selective SLM--LLM collaboration
    framework in which an SLM performs the primary reasoning and a frontier LLM
    provides targeted assistance only when the local reasoning trajectory is
    estimated to be unreliable.

    \item We train the local solver for \emph{highlighted-error self-correction}, where the advisor identifies the erroneous span and provides targeted corrective feedback, and the solver uses this localized guidance to correct its own failed reasoning and produce a revised solution. 
    
    \item We introduce DPO-CGS, which combines DPO with CGS to learn fine-grained reliability signals over intermediate reasoning chunks. These scores are used at inference time to determine when external refinement is needed and to identify the lowest-scoring reasoning chunk, which is then passed to the frontier advisor along with the original problem and the complete solver trajectory for targeted diagnosis and corrective feedback.

    \item We conduct a comprehensive evaluation across eleven
    benchmarks spanning mathematical reasoning and code generation. SRLA
    reduces per-problem API cost by up to 94\% while matching or exceeding
    direct frontier-model accuracy on the majority of evaluated benchmarks,
    owing to the proposed selective collaboration scheme. 

    \item We compare SRLA with established routing and iterative refinement
    approaches, including Self-Refine, Reflexion, CRITIC, REFINER, and RL-Tango. SRLA achieves higher accuracy than the strongest reported
    refinement baseline on 10 of the 11 evaluated benchmarks, including improvements of 40\% on AIME 2026 and 18\% on MBPP, demonstrating the effectiveness of selective frontier-model advising over conventional refinement strategies. 

\end{itemize}

\section{Related Work}

\noindent\textbf{Iterative Refinement and Feedback-Guided Correction.}
Prior work shows that language-model outputs can be improved through critique, feedback, and revision. Self Refine~\citep{madaan2023self} alternates between generation, self-feedback, and refinement, while CRITIC~\citep{gou2024critic} incorporates external tool feedback into correction. REFINER~\citep{paul2024refiner} trains a separate critic to provide structured feedback over intermediate reasoning, which a generator then uses to improve its solution. More recently, DeepCritic~\citep{yang2025deepcritic}
performs step-wise verification and produces detailed critiques for reasoning correction. These works demonstrate the value of fine-grained feedback for improving unsuccessful reasoning trajectories.

\noindent\textbf{Small--Large Model Collaboration and Selective Routing.}
A growing line of work studies how models of different capabilities can
collaborate while controlling inference cost. RouteLLM~\citep{ong2025routellm}
learns to route queries between weaker and stronger models from preference
data, while BEST-Route~\citep{ding2025best} jointly determines model selection
and test-time sampling according to query difficulty. Route-and-Reason
\citep{shao2025route} extends this idea by decomposing problems into subtasks
and assigning them to heterogeneous models. More closely related approaches
retain the smaller model as the primary reasoner while using stronger models
selectively. SMART~\citep{kim2025guiding} replaces unreliable reasoning steps
with larger-model generations, MentorCollab~\citep{wang2026mentorcollab}
selectively incorporates mentor-generated lookahead segments, and
COREA~\citep{zhang2026confidence} defers low-confidence queries to a larger
model. These methods illustrate different strategies for reducing reliance on
large-model inference through adaptive collaboration.

\noindent\textbf{Process-Level Reliability and Cost-Efficient Reasoning.}
Another line of work develops fine-grained signals for evaluating intermediate
reasoning and allocating test-time computation. Process reward models evaluate
individual reasoning steps rather than only final answers. Rewarding
Progress~\citep{setlur2025rewarding} defines process rewards through changes
in the likelihood of eventually reaching a correct solution, while
AdaptiveStep~\citep{liu2025adaptivestep} uses model confidence to identify
reasoning-step boundaries. ThinkPRM~\citep{khalifa2025process} develops a
generative verifier for intermediate reasoning, and
ReasonFlux-PRM~\citep{zou2026reasonflux} combines step-level and
trajectory-level supervision. RoRo~\citep{ye2026rubric} further connects
process-level reliability estimation with adaptive model routing. Related work
on test-time efficiency similarly allocates computation according to problem
difficulty rather than applying a uniform inference budget
\citep{ding2025best,shao2025route,setlur2025rewarding,khalifa2025process}.

SRLA integrates selective SLM--LLM collaboration, localized advisor feedback, and chunk-level reliability estimation within a unified framework. Rather than routing the entire problem to a stronger model or directly replacing uncertain reasoning with frontier-model generations, SRLA keeps the SLM responsible for
both the initial reasoning and subsequent self-correction. The local solver is trained to correct its own failed reasoning using an advisor-highlighted error span and targeted feedback. At inference time, SRLA derives chunk-level reliability signals locally through CGS and invokes the frontier model only
when those signals indicate that external review may be useful. When invoked, the frontier model acts as an advisor rather than as the primary solver, providing targeted corrective feedback while the SLM remains responsible for producing the final solution.

\begin{figure}[t]
\centering
\includegraphics[width=\textwidth]{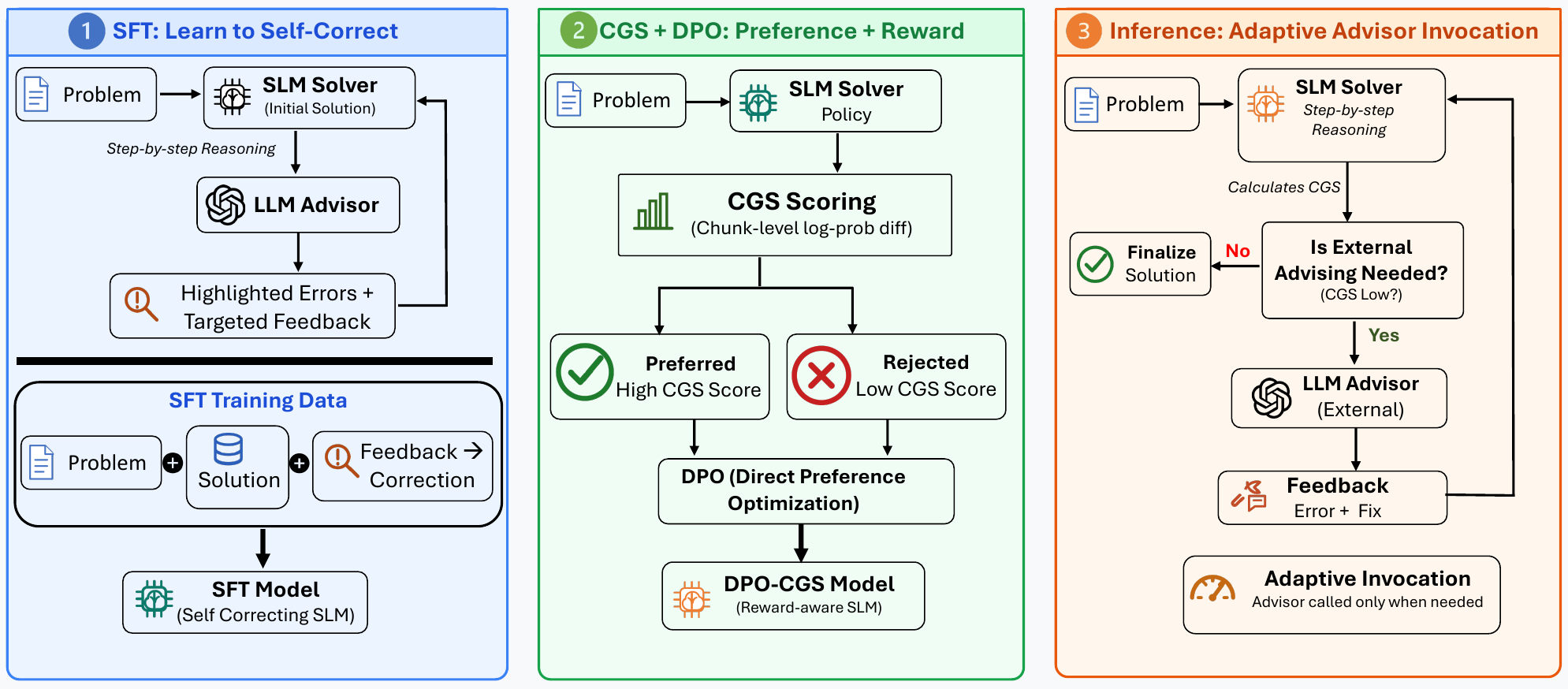}
\caption{The SRLA framework. \textbf{Stage 1:} the SLM solver produces an
initial step-by-step solution, which the LLM advisor annotates with a
highlighted error span and targeted feedback; these
(problem, solution, feedback $\rightarrow$ correction) triples form the SFT
corpus that yields a self-correcting solver. \textbf{Stage 2:}
solutions sampled from the policy are scored chunk-by-chunk with CGS --- the log-probability difference between policy and reference
--- and high- versus low-scoring chunks form preference pairs for DPO, producing
the reward-aware DPO-CGS model. \textbf{Stage 3:} at inference time, the SLM generates a complete solution,
which is scored chunk by chunk using CGS. The chunk scores are aggregated to determine whether external feedback is needed. If the gate is triggered, the advisor receives the problem, complete trajectory, and lowest-scoring chunk as a localization cue, and provides corrective feedback that the SLM uses to generate a revised solution.}
\label{fig:SRLA-framework}
\end{figure}

\section{Methodology}
\label{sec:method}

SRLA trains an SLM to correct its own errors under supervision from a stronger model, and then, at inference time, spends that supervision sparingly. The framework has three stages, illustrated in Figure~\ref{fig:SRLA-framework}: supervised fine-tuning on advisor-corrected traces, preference optimization against a chunk-level reward, and an adaptive inference loop that invokes the external advisor only when the reward signal indicates it is needed.

\subsection{Stage 1: Supervised Fine-Tuning for Self-Correction}

As illustrated in Stage~1 of Figure~\ref{fig:SRLA-framework}, SRLA first trains the local solver to correct unsuccessful reasoning using \emph{span-anchored advisor feedback}. Let $\pi_\theta$ denote the local SLM solver and $\mathcal{A}$ the external advisor. Given an input problem $x$, the solver generates an initial reasoning trajectory
\begin{equation*}
    y_{\mathrm{init}}
    \sim
    \pi_\theta(\cdot \mid x).
\end{equation*}
When $y_{\mathrm{init}}$ is incorrect, the failed trajectory is provided to the advisor together with the original problem. Conditioned on $x$ and
$y_{\mathrm{init}}$, the advisor identifies an erroneous span $e$, produces corrective feedback $f$, and generates a corrected trajectory
$y_{\mathrm{corr}}$:
\begin{equation*}
    (x,y_{\mathrm{init}})
    \xrightarrow{\mathcal{A}}
    (e,f,y_{\mathrm{corr}}).
\end{equation*}
Here, $e$ denotes the localized error, $f$ the corresponding corrective guidance, and $y_{\mathrm{corr}}$ the corrected full solution generated in the context of the failed reasoning trajectory. Because the correction is conditioned on the failed attempt, the supervision preserves a direct connection between the solver's original error and the reasoning needed to correct it.

Each Stage~1 training instance is represented as
\begin{equation*}
    \bigl(x,y_{\mathrm{init}},e,f\bigr)
    \longrightarrow
    y_{\mathrm{corr}}.
\end{equation*}
Defining the conditioning context as $z=(x,y_{\mathrm{init}},e,f)$, the resulting policy $\pi_{\mathrm{sft}}$ is trained to maximize the likelihood of the corrected trajectory. Equivalently, we minimize
\begin{equation*}
\mathcal{L}_{\mathrm{SFT}}
=
-\sum_{t=1}^{|y_{\mathrm{corr}}|}
\log
\pi_{\mathrm{sft}}
\left(
y_{\mathrm{corr},t}
\mid
z,
y_{\mathrm{corr},<t}
\right).
\end{equation*}

The supervision is both \emph{span-anchored} and
\emph{trajectory-conditioned}: feedback $f$ is associated with a specific error span $e$ in $y_{\mathrm{init}}$, while the target is the complete corrected trajectory $y_{\mathrm{corr}}$. This trains the solver to incorporate localized corrective feedback and propagate the correction through the resulting solution.

Unlike conventional solution-level SFT, which learns a mapping from a problem $x$ to a target solution $y$, Stage~1 learns the feedback-conditioned transformation
\begin{equation*}
    (y_{\mathrm{init}},e,f)
    \longrightarrow
    y_{\mathrm{corr}},
\end{equation*}
conditioned on $x$. The resulting policy $\pi_{\mathrm{sft}}$ provides the feedback-following capability required for selective collaboration and serves as both the initialization and frozen reference policy for Stage~2. Complete training details are provided in Appendix~\ref{app:training_details}.

\subsection{Stage 2: Chunk-level Guided Scoring (CGS)}
\label{sec:stage2_cgs}

Stage~2 introduces CGS to measure how preference optimization changes the policy relative to the feedback-trained reference model at the level of individual reasoning chunks. Let $c_k$ denote the $k$-th chunk of a reasoning trajectory and $\pi_{\mathrm{sft}}$ the frozen Stage~1 reference policy. For a chunk $c_k$, we define
\begin{equation}
\mathrm{CGS}(c_k)
=
\frac{1}{|c_k|}
\sum_{t \in c_k}
\left[
\log \pi_{\theta}(y_t \mid x,y_{<t})
-
\log \pi_{\mathrm{sft}}(y_t \mid x,y_{<t})
\right].
\label{eq:cgs}
\end{equation}

Both likelihoods are computed by teacher forcing over the same prefix. Consequently, CGS measures the change in token likelihood induced by preference optimization while controlling for reasoning context. A positive CGS value indicates that $\pi_{\theta}$ assigns greater likelihood to the chunk than $\pi_{\mathrm{sft}}$, whereas a negative value indicates a decrease relative
to the reference policy. This chunk-level formulation preserves local variations in the reasoning trajectory that could be obscured by a single solution-level score. CGS therefore provides a localized signal over individual reasoning chunks without requiring the solver to explicitly predict whether its reasoning is correct.

\noindent\textbf{Preference optimization.}
Starting from the Stage~1 policy, we optimize $\pi_{\theta}$ using Direct Preference Optimization (DPO), with $\pi_{\mathrm{sft}}$ kept fixed as the reference policy. For each preference triplet
$(z_k,c_k^{+},c_k^{-}) \in \mathcal{D}_{\mathrm{pref}}$, $c_k^{+}$ denotes the preferred chunk from the corrected trajectory, $c_k^{-}$ the rejected chunk from the failed trajectory, and $z_k$ their associated reasoning context. The DPO objective is
\begin{equation}
\mathcal{L}_{\mathrm{DPO}}(\theta)
=
-\mathbb{E}_{(z_k,c_k^{+},c_k^{-})
\sim\mathcal{D}_{\mathrm{pref}}}
\left[
\log \sigma
\left(
\beta
\log
\frac{\pi_{\theta}(c_k^{+}\mid z_k)}
     {\pi_{\mathrm{sft}}(c_k^{+}\mid z_k)}
-
\beta
\log
\frac{\pi_{\theta}(c_k^{-}\mid z_k)}
     {\pi_{\mathrm{sft}}(c_k^{-}\mid z_k)}
\right)
\right],
\label{eq:dpo}
\end{equation}
where $\beta$ controls the strength of the preference objective. The resulting policy is denoted by $\pi_{\mathrm{cgs}}$.

The same frozen Stage~1 policy $\pi_{\mathrm{sft}}$ is used as the reference for both DPO training and CGS computation. DPO encourages
$\pi_{\mathrm{cgs}}$ to assign greater relative likelihood to preferred reasoning chunks, while CGS measures the resulting policy--reference likelihood shift. Thus, Stage~2 training and the selective-advisor gate are connected through the same policy--reference comparison.

\subsection{Stage 3: Adaptive Advisor Invocation}
\label{sec:stage3_adaptive}

At inference time, the frontier advisor is invoked only when the locally computed CGS signal indicates that external guidance may be beneficial. Stage~3 separates two functions of the chunk-level scores: their aggregate value determines \emph{whether} the advisor should be invoked, while the lowest-scoring chunk indicates \emph{where} the reasoning appears least supported relative to the reference policy.

Given an input problem $x$, SRLA proceeds as follows:

\begin{enumerate}

    \item \textbf{Solve.}
    The local policy $\pi_{\mathrm{cgs}}$ generates an initial complete
    reasoning trajectory
    $y^{(1)} \sim \pi_{\mathrm{cgs}}(\cdot \mid x)$.

    \item \textbf{Score.}
    The generated trajectory is partitioned into $K$ reasoning chunks
    $(c_1,\ldots,c_K)$, and CGS is computed for each chunk according to
    Equation~\ref{eq:cgs}. We aggregate these scores using their mean:
    \[
        s_{\mathrm{avg}}
        =
        \frac{1}{K}
        \sum_{k=1}^{K}
        \mathrm{CGS}(c_k).
    \]

    \item \textbf{Gate.}
    If $s_{\mathrm{avg}} \geq \tau$, the trajectory is considered sufficiently
    reliable and finalized locally. Otherwise, the gate opens and SRLA invokes
    the frontier advisor.

    \item \textbf{Localize.}
    When the gate opens, SRLA identifies the lowest-scoring chunk
    \[
        k^{\ast}
        =
        \arg\min_k \mathrm{CGS}(c_k),
        \qquad
        c_{k^{\ast}}
        =
        \arg\min_{c_k}\mathrm{CGS}(c_k).
    \]
    This chunk is not assumed to be the only erroneous part of the solution;
    rather, it serves as a localization cue indicating where the
    preference-optimized policy exhibits the weakest relative support.

    \item \textbf{Advise.}
    When the gate opens, the advisor $\mathcal{A}$ receives the original
    problem $x$, the complete solver trajectory $y^{(1)}$, and the
    lowest-CGS chunk $c_{k^{\ast}}$ as an additional diagnostic cue. The
    advisor inspects the complete trajectory and returns a highlighted error
    together with targeted corrective feedback.

    \item \textbf{Revise.}
    If external guidance is obtained, the local solver performs a targeted
    revision of its initial solution conditioned on the advisor feedback:
    \[
        y^{(2)}
        \sim
        \pi_{\mathrm{cgs}}(\cdot \mid x,r_{\mathcal{A}}),
    \]
    where $r_{\mathcal{A}}$ denotes the advisor-provided feedback. The revised
    trajectory incorporates this guidance while directly revising the first
    trajectory.

\end{enumerate}

This design separates \emph{global intervention} from \emph{local diagnosis}. The aggregate CGS score controls whether frontier-model assistance is used, while the minimum-CGS chunk provides a localized cue for the advisor. Thus, the same chunk-level scores support both selective external computation and targeted corrective feedback.

\section{Experiments}
\label{sec:experiments}

\subsection{Setup}

\noindent\textbf{Models.}
We evaluate SRLA with multiple local solvers across the two task domains. For
mathematical reasoning, we use \texttt{Qwen3.5-9B} \citep{qwen3.5} and \texttt{Qwen2.5-Math-7B-Instruct} \citep{yang2024qwen2} as local solvers. For code generation, we use \texttt{Qwen3.5-9B} \citep{qwen3.5} and \texttt{Qwen2.5-Coder-7B-Instruct} \citep{hui2024qwen2}. GPT-5.4 serves as the frontier advisor in all settings. SRLA builds on each local solver through two stages of parameter-efficient adaptation: Stage~1 produces the feedback-conditioned policy $\pi_{\mathrm{sft}}$, and Stage~2 produces the preference-optimized policy $\pi_{\mathrm{cgs}}$. At inference time, $\pi_{\mathrm{cgs}}$ performs the primary reasoning, while GPT-5.4 is invoked only when the CGS-based gate triggers external review. We additionally evaluate the corresponding unrefined local solver (\textsc{Base}) and direct GPT-5.4 inference.

\noindent\textbf{Benchmarks.}
We evaluate SRLA across two reasoning-intensive domains: mathematical reasoning and code generation. The mathematical evaluation includes AIME 2024 \citep{aime24}, AIME 2025 \citep{aime25}, AIME 2026 \citep{aime26}, AMC23 \citep{mathai2023amc}, and MinervaMath \citep{lewkowycz2022solving}. For code generation, we use HumanEval \citep{chen2021evaluating}, MBPP \citep{austin2021program}, CodeContests \citep{li2022competition}, and the Easy, Medium, and Hard subsets of LeetCode \citep{xia2025leetcodedataset}. In total, our evaluation covers eleven settings spanning competition-level mathematics,
general-purpose program synthesis, and algorithmic coding problems of increasing difficulty. Descriptions of evaluation benchmarks are
provided in Appendix~\ref{app:benchmark_details}.

\noindent\textbf{Evaluation and Baselines.}
We evaluate all methods using task accuracy and external API cost per problem.
For mathematical reasoning, predictions are compared against the corresponding
gold answers. For code generation, generated solutions are executed against
the benchmark test cases and are considered correct only when they pass the
required evaluation suite. Local-model inference incurs no external API cost;
we therefore report external cost only for methods that invoke a frontier model
or other external service. We compare SRLA against the corresponding local solver, direct GPT-5.4 inference, and several representative refinement and verification methods:
Self-Refine~\citep{madaan2023self}, Reflexion~\citep{shinn2023reflexion},
CRITIC~\citep{gou2024critic}, REFINER~\citep{paul2024refiner}, and
RL-Tango~\citep{zha2026rl}. These baselines cover self-generated refinement,
reflection-based reasoning, tool-assisted critique, intermediate-feedback
refinement, and verifier-guided optimization. A technical comparison is
provided in
Table~\ref{tab:method-comparison} for these baselines.

All baselines use matched model backbones, decoding
configurations, token limits, and refinement budgets,
with consistent task instructions and method-specific
prompts. Additional selective-routing comparisons use
Qwen3.5-9B and GPT-5.4, with confidence-based cascades
matched to SRLA's advisor invocation rates on each
benchmark.

\subsection{Main Results}

\noindent\textbf{Mathematical reasoning.}
Table~\ref{tab:SRLA-v5-math} reports the mathematical reasoning results. SRLA matches or exceeds GPT-5.4 accuracy on four of the five benchmarks while using less external API inference. On AIME
2024, SRLA achieves 80.0\% accuracy, improving over GPT-5.4 by
3.3 percentage points while reducing the API cost per problem from
\$0.0144 to \$0.0014. The gains are larger on AIME 2025 and AIME 2026, where SRLA reaches 63.3\% and 80.0\%, compared with 53.3\% and 60.0\% for GPT-5.4, corresponding to improvements of 10.0 and 20.0 percentage points, respectively.

On AMC23, SRLA matches GPT-5.4 at 92.5\% accuracy while reducing
the external API cost from \$0.0088 to \$0.0040 per problem. MinervaMath
shows a different trade-off: GPT-5.4 achieves 76.5\%, while SRLA obtains
71.32\%. However, SRLA reduces the corresponding API cost from \$0.0047 to
\$0.0004 per problem. Overall, the mathematical results show that selective
advisor invocation can substantially reduce frontier-model usage while
matching or improving direct GPT-5.4 performance on most benchmarks. 

\begin{table*}[t]
\centering
\caption{
Mathematical reasoning performance with Qwen3.5-9B as the local solver.
We report accuracy (\%) and external API cost in U.S. cents per problem.
Methods are grouped by whether they rely solely on local inference, use external
feedback, or directly invoke the frontier model.
Bold denotes the highest accuracy and, among methods using an external model,
the lowest API cost for each benchmark. ``--'' indicates no external API cost.
}\label{tab:SRLA-v5-math}
\vspace{.5em}
\small
\setlength{\tabcolsep}{3.2pt}
\renewcommand{\arraystretch}{1.10}
\begin{tabular}{lcccccccccc}
\toprule
& \multicolumn{2}{c}{\textbf{AIME-2024}}
& \multicolumn{2}{c}{\textbf{AIME-2025}}
& \multicolumn{2}{c}{\textbf{AIME-2026}}
& \multicolumn{2}{c}{\textbf{AMC23}}
& \multicolumn{2}{c}{\textbf{MinervaMath}} \\
\cmidrule(lr){2-3}
\cmidrule(lr){4-5}
\cmidrule(lr){6-7}
\cmidrule(lr){8-9}
\cmidrule(lr){10-11}

\textbf{Method}
& \textbf{Acc. $\uparrow$} & \textbf{Cost $\downarrow$}
& \textbf{Acc. $\uparrow$} & \textbf{Cost $\downarrow$}
& \textbf{Acc. $\uparrow$} & \textbf{Cost $\downarrow$}
& \textbf{Acc. $\uparrow$} & \textbf{Cost $\downarrow$}
& \textbf{Acc. $\uparrow$} & \textbf{Cost $\downarrow$} \\
\midrule

\multicolumn{11}{l}{\textit{Local-only baselines}} \\[-2pt]

BASE
& 30.00 & --
& 23.33 & --
& 30.00 & --
& 75.00 & --
& 66.18 & -- \\

Self-Refine
& 33.33 & --
& 26.67 & --
& 33.33 & --
& 75.00 & --
& 64.34 & -- \\

Reflexion
& 40.00 & --
& 26.67 & --
& 36.67 & --
& 85.00 & --
& 66.18 & -- \\

CRITIC
& 30.00 & --
& 26.67 & --
& 33.33 & --
& 77.50 & --
& 66.34 & -- \\

\midrule
\multicolumn{11}{l}{\textit{External-feedback baselines}} \\[-2pt]

REFINER
& 40.00 & 0.41
& 33.33 & 0.41
& 40.00 & 0.42
& 77.50 & \textbf{0.39}
& 68.01 & 0.35 \\

RL-Tango
& 40.00 & 0.96
& 36.67 & 0.91
& 36.67 & 0.99
& 85.00 & 0.94
& 73.16 & 0.92 \\

\midrule
\multicolumn{11}{l}{\textit{Frontier-model direct inference}} \\[-2pt]

GPT-5.4
& 76.67 & 1.44
& 53.30 & 1.84
& 60.00 & 1.88
& \textbf{92.50} & 0.88
& \textbf{76.50} & 0.47 \\

\midrule
\multicolumn{11}{l}{\textit{Ours}} \\[-2pt]

\textbf{SRLA}
& \textbf{80.00} & \textbf{0.14}
& \textbf{63.30} & \textbf{0.14}
& \textbf{80.00} & \textbf{0.14}
& \textbf{92.50} & 0.40
& 71.32 & \textbf{0.04} \\

\bottomrule
\end{tabular}%
\end{table*}

\begin{table*}[t]
\centering
\caption{
Code-generation performance with Qwen3.5-9B as the local solver.
We report accuracy (\%) and external API cost in U.S. cents per problem.
Methods are grouped by whether they rely solely on local inference, use external
feedback, or directly invoke the frontier model.
Bold denotes the highest accuracy and, among methods using an external model,
the lowest API cost for each benchmark. ``--'' indicates no external API cost.
}
\label{tab:SRLA-v7-coding}
\vspace{.5em}
\scriptsize
\setlength{\tabcolsep}{3.0pt}
\renewcommand{\arraystretch}{1.10}

\resizebox{\textwidth}{!}{%
\begin{tabular}{lcccccccccccc}
\toprule
& \multicolumn{2}{c}{\textbf{HumanEval}}
& \multicolumn{2}{c}{\textbf{MBPP}}
& \multicolumn{2}{c}{\textbf{CodeContests}}
& \multicolumn{2}{c}{\textbf{LeetCode Easy}}
& \multicolumn{2}{c}{\textbf{LeetCode Medium}}
& \multicolumn{2}{c}{\textbf{LeetCode Hard}} \\
\cmidrule(lr){2-3}
\cmidrule(lr){4-5}
\cmidrule(lr){6-7}
\cmidrule(lr){8-9}
\cmidrule(lr){10-11}
\cmidrule(lr){12-13}

\textbf{Method}
& \textbf{Acc. $\uparrow$} & \textbf{Cost $\downarrow$}
& \textbf{Acc. $\uparrow$} & \textbf{Cost $\downarrow$}
& \textbf{Acc. $\uparrow$} & \textbf{Cost $\downarrow$}
& \textbf{Acc. $\uparrow$} & \textbf{Cost $\downarrow$}
& \textbf{Acc. $\uparrow$} & \textbf{Cost $\downarrow$}
& \textbf{Acc. $\uparrow$} & \textbf{Cost $\downarrow$} \\
\midrule

\multicolumn{13}{l}{\textit{Local-only baselines}} \\[-2pt]

BASE
& 59.76 & --
& 43.19 & --
& 4.55 & --
& 69.00 & --
& 43.00 & --
& 18.00 & -- \\

Self-Refine
& 88.40 & --
& 45.90 & --
& 13.60 & --
& 72.00 & --
& 46.00 & --
& 28.00 & -- \\

Reflexion
& 88.40 & --
& 66.10 & --
& 16.70 & --
& 79.00 & --
& 50.00 & --
& 29.00 & -- \\

CRITIC
& 88.40 & --
& 61.10 & --
& 15.20 & --
& 79.00 & --
& 49.00 & --
& 25.00 & -- \\

\midrule
\multicolumn{13}{l}{\textit{External-feedback baselines}} \\[-2pt]

REFINER
& 90.24 & 0.20
& 72.00 & 0.18
& 30.30 & 0.51
& 82.00 & 0.20
& 60.00 & 0.27
& 36.00 & 0.32 \\

RL-Tango
& 89.60 & 0.63
& 66.90 & 0.61
& 10.60 & 0.98
& 81.00 & 0.77
& 59.00 & 0.87
& 31.00 & 0.89 \\

\midrule
\multicolumn{13}{l}{\textit{Frontier-model direct inference}} \\[-2pt]

GPT-5.4
& 94.50 & 0.18
& 66.50 & 0.06
& 42.40 & 0.44
& 82.00 & 0.12
& \textbf{73.00} & 0.19
& 69.00 & 0.29 \\

\midrule
\multicolumn{13}{l}{\textit{Ours}} \\[-2pt]

\textbf{SRLA}
& \textbf{98.10} & \textbf{0.01}
& \textbf{90.00} & \textbf{0.04}
& \textbf{47.00} & \textbf{0.37}
& \textbf{83.00} & \textbf{0.11}
& 65.00 & \textbf{0.18}
& \textbf{76.60} & \textbf{0.14} \\

\bottomrule
\end{tabular}%
}
\end{table*}

\noindent\textbf{Code generation.}
Table~\ref{tab:SRLA-v7-coding} reports the code-generation results. SRLA
improves substantially over the unrefined local solver on all six benchmarks
and achieves the highest accuracy on HumanEval, MBPP, CodeContests,
LeetCode Easy, and LeetCode Hard. On HumanEval, SRLA reaches
98.1\%, compared with 94.5\% for direct GPT-5.4, while reducing
external API cost from 0.18 to 0.01 cents per problem. On MBPP, SRLA obtains
90.0\%, outperforming GPT-5.4 at 66.5\% and the strongest
external-guidance baseline, REFINER, at 72.0\%.

The gains extend to the more algorithmic benchmarks. SRLA achieves
47.0\% on CodeContests, exceeding GPT-5.4 by 4.6 percentage
points, and 76.6\% on LeetCode Hard, improving over GPT-5.4 by
7.6 points. On LeetCode Easy, SRLA reaches 83.0\%, compared with
82.0\% for both GPT-5.4 and REFINER. LeetCode Medium is the only coding
benchmark on which direct GPT-5.4 performs better, achieving 73.0\% compared
with 65.0\% for SRLA. These results indicate that selective frontier-model
guidance can improve the local solver across a broad range of coding tasks,
although its benefit is not uniform across all benchmarks.

\subsection{Comparison with Baselines}

Table~\ref{tab:SRLA-v5-math} compares SRLA with existing refinement and
verification baselines on mathematical reasoning. Across AIME 2024, AIME 2025,
and AIME 2026, SRLA achieves 80.0\%, 63.3\%, and 80.0\% accuracy,
respectively, outperforming Self-Refine, Reflexion, CRITIC, REFINER, and
RL-Tango wherever corresponding results are available. The largest margin
appears on AIME 2026, where SRLA reaches 80.0\%, compared with 40.0\% for the
strongest available refinement baseline. On AMC23, SRLA achieves 92.5\%,
exceeding RL-Tango at 85.0\% and REFINER at 77.5\%. MinervaMath is the only
mathematical benchmark on which a refinement baseline performs better, with
RL-Tango reaching 73.2\% compared with 71.32\% for SRLA.

Table~\ref{tab:SRLA-v7-coding} shows a consistent advantage on code
generation. SRLA outperforms all five refinement baselines across all six
benchmarks. On HumanEval, SRLA achieves 98.1\%, compared with 90.24\% for
REFINER, while on MBPP it reaches 90.0\% versus 72.0\% for the strongest
refinement baseline. The gains are also substantial on the more challenging
benchmarks: SRLA obtains 47.0\% on CodeContests compared with 30.3\% for
REFINER, and 76.6\% on LeetCode Hard compared with 36.0\%. On LeetCode Easy
and Medium, SRLA reaches 83.0\% and 65.0\%, respectively, exceeding the
strongest refinement baselines at 82.0\% and 60.0\%.

Overall, SRLA provides stronger performance than the evaluated refinement
baselines across all coding benchmarks and most mathematical reasoning
benchmarks. Unlike methods that apply refinement or external guidance more
uniformly, SRLA uses the DPO-CGS signal to determine when additional review is
needed and invokes the frontier advisor selectively. The results indicate that
this combination of learned chunk-level scoring and selective advisor
intervention is more effective than the evaluated refinement strategies in
most of the tested settings. 


\begin{wrapfigure}{r}{0.50\textwidth}
    \centering
    \vspace{-1pt}
    \includegraphics[width=\linewidth]
    {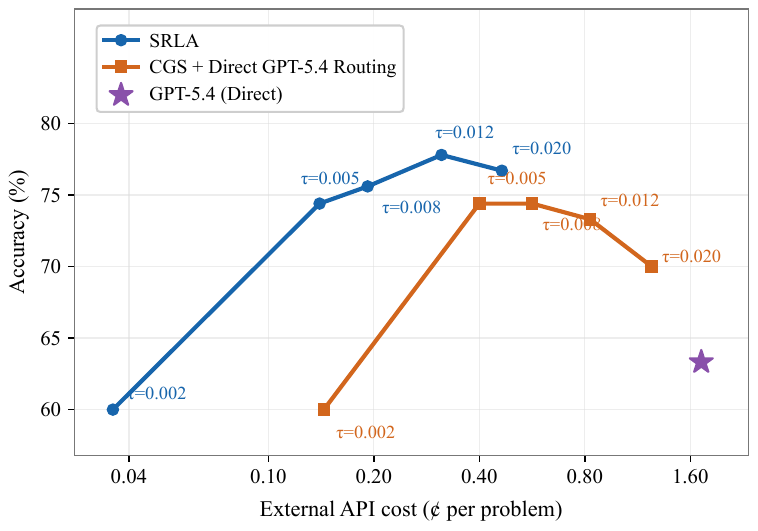}
    \caption{
    Accuracy--cost trade-off of SRLA and CGS-based direct
    GPT-5.4 routing across CGS thresholds on AIME 2024--2026
    (90 problems). Costs represent external API expenditure
    per problem.
    }
    \label{fig:srla_pareto}
    \vspace{-30pt}
\end{wrapfigure}
\noindent\textbf{Comparison with selective routing.} To assess the benefit of targeted advice over full delegation,
we compare SRLA with confidence-based cascades inspired by
FrugalGPT \citep{chen2023frugalgpt} and COREA
\citep{zhang2026confidence}, and CGS-based direct GPT-5.4
routing. As shown in Table~\ref{tab:SRLA-routing-math},
SRLA matches or exceeds direct routing accuracy on three
of five benchmarks while consistently reducing external
API costs. On AIME benchmarks, SRLA achieves competitive
accuracy at approximately 2--4$\times$ lower API cost,
demonstrating the efficiency of targeted feedback over
complete solution delegation.

\begin{table*}[t]
\centering
\caption{
Comparison with selective routing baselines on mathematical
reasoning using Qwen3.5-9B. Accuracy (\%) and external API
cost (cents/problem) are reported. Bold denotes the highest
accuracy and lowest API cost per benchmark.
}
\label{tab:SRLA-routing-math}
\vspace{.5em}
\small
\setlength{\tabcolsep}{2.5pt}
\renewcommand{\arraystretch}{1.10}

\resizebox{\textwidth}{!}{%
\begin{tabular}{lcccccccccc}
\toprule
& \multicolumn{2}{c}{\textbf{AIME-2024}}
& \multicolumn{2}{c}{\textbf{AIME-2025}}
& \multicolumn{2}{c}{\textbf{AIME-2026}}
& \multicolumn{2}{c}{\textbf{AMC23}}
& \multicolumn{2}{c}{\textbf{MinervaMath}} \\
\cmidrule(lr){2-3}
\cmidrule(lr){4-5}
\cmidrule(lr){6-7}
\cmidrule(lr){8-9}
\cmidrule(lr){10-11}

\textbf{Method}
& \textbf{Acc. $\uparrow$} & \textbf{Cost $\downarrow$}
& \textbf{Acc. $\uparrow$} & \textbf{Cost $\downarrow$}
& \textbf{Acc. $\uparrow$} & \textbf{Cost $\downarrow$}
& \textbf{Acc. $\uparrow$} & \textbf{Cost $\downarrow$}
& \textbf{Acc. $\uparrow$} & \textbf{Cost $\downarrow$} \\
\midrule

\multicolumn{11}{l}{\textit{Confidence-based cascades}} \\[-2pt]

Confidence Cascade (Log-prob)
& 80.00 & 0.20
& \textbf{70.00} & 0.30
& 70.00 & 0.20
& \textbf{92.50} & 0.60
& 67.28 & 0.10 \\

Confidence Cascade (Entropy)
& 80.00 & 0.20
& \textbf{70.00} & 0.30
& 70.00 & 0.40
& \textbf{92.50} & 0.60
& 67.65 & 0.10 \\

\midrule
\multicolumn{11}{l}{\textit{CGS-based direct routing}} \\[-2pt]

CGS + Direct GPT-5.4
& \textbf{83.33} & 0.30
& 66.67 & 0.40
& 73.33 & 0.50
& \textbf{92.50} & 0.70
& 67.28 & 0.10 \\

\midrule
\multicolumn{11}{l}{\textit{Frontier-model direct inference}} \\[-2pt]

GPT-5.4
& 76.67 & 1.44
& 53.30 & 1.84
& 60.00 & 1.88
& \textbf{92.50} & 0.88
& \textbf{76.50} & 0.47 \\

\midrule
\multicolumn{11}{l}{\textit{Ours}} \\[-2pt]

SRLA
& 80.00 & \textbf{0.14}
& 63.30 & \textbf{0.14}
& \textbf{80.00} & \textbf{0.14}
& \textbf{92.50} & \textbf{0.40}
& 71.32 & \textbf{0.04} \\

\bottomrule
\end{tabular}%
}
\end{table*}

\subsection{Accuracy--Cost Trade-off}
\label{sec:accuracy_cost}

Table~\ref{tab:srla_tradeoff_summary} summarizes the accuracy change and external API-cost reduction achieved by SRLA relative to direct GPT-5.4 inference. Across all eleven benchmarks, SRLA reduces external API cost, while matching or improving GPT-5.4 accuracy on nine of them. The results therefore highlight that the reduction in frontier-model usage generally does not come at the expense of task performance.

\begin{table*}[t]
\centering
\caption{
Accuracy gains and API-cost savings of SRLA relative to direct GPT-5.4 inference.
$\Delta$ Acc. reports the change in accuracy in percentage points (pp), where
positive values favor SRLA. Cost Saving reports the percentage reduction in
external API cost achieved by SRLA; higher values indicate greater savings.
}
\label{tab:srla_tradeoff_summary}

\small
\setlength{\tabcolsep}{8pt}
\renewcommand{\arraystretch}{1.15}
\resizebox{\textwidth}{!}{
\begin{tabular}{lcc@{\hspace{20pt}}lcc}
\toprule
\multicolumn{3}{c}{\textbf{Mathematical Reasoning}}
&
\multicolumn{3}{c}{\textbf{Code Generation}} \\
\cmidrule(lr){1-3}
\cmidrule(lr){4-6}

\textbf{Benchmark}
& \textbf{$\Delta$ Acc. (pp) $\uparrow$}
& \textbf{Cost Saving (\%) $\uparrow$}
& \textbf{Benchmark}
& \textbf{$\Delta$ Acc. (pp) $\uparrow$}
& \textbf{Cost Saving (\%) $\uparrow$} \\
\midrule

AIME'24
& +3.3
& 90.3
& HumanEval
& +3.6
& 94.4 \\

AIME'25
& +10.0
& 92.4
& MBPP
& +23.5
& 33.3 \\

AIME'26
& +20.0
& 92.6
& CodeContests
& +4.6
& 15.9 \\

AMC'23
& 0.0
& 54.5
& LC-Easy
& +1.0
& 8.3 \\

Minerva
& $-$5.2
& 91.5
& LC-Medium
& $-$8.0
& 5.3 \\

&
&
&
LC-Hard
& +7.6
& 51.7 \\

\bottomrule
\end{tabular}
}
\end{table*}

For mathematical reasoning, SRLA achieves particularly favorable trade-offs on the AIME benchmarks. API cost is reduced by more than 90\% on AIME 2024, AIME 2025, and AIME 2026, while accuracy improves by 3.3, 10.0, and 20.0 percentage points, respectively. On AMC23, SRLA preserves the same accuracy as direct GPT-5.4 while reducing external API cost by 54.5\%. MinervaMath represents the main exception: SRLA reduces API cost by 91.5\%, but its accuracy is 5.2 percentage points lower than GPT-5.4. Overall, the mathematical results show that substantial reductions in frontier-model usage can be achieved while maintaining or improving accuracy on four of the five benchmarks. A similar pattern is observed for code generation. SRLA improves accuracy on five of the six benchmarks while reducing external API cost in every case. The largest gain occurs on MBPP, where accuracy increases by 23.5 percentage points alongside a 33.3\% cost reduction. SRLA also achieves higher accuracy
on HumanEval, CodeContests, LeetCode Easy, and LeetCode Hard, with the largest cost saving observed on HumanEval at 94.4\%. LeetCode Medium is the only coding benchmark where SRLA trades accuracy for lower cost, with an 8.0-point decrease in accuracy and a 5.3\% reduction in API expenditure.

Overall, these results show that SRLA shifts the majority of reasoning to the local solver while reserving GPT-5.4 for selectively triggered review. This selective allocation consistently reduces external inference cost and, in nine of the eleven evaluation settings, preserves or improves accuracy relative to direct frontier-model inference. Furthermore, Figure~\ref{fig:srla_pareto} illustrates the accuracy--cost trade-off across CGS thresholds on pooled AIME 2024--2026. At $\tau=0.005$, SRLA matches CGS-based direct routing at 74.4\% accuracy while achieving approximately 2.9$\times$ lower external API cost (0.14 vs.\ 0.40 cents/problem), highlighting the efficiency of targeted
advisor intervention.

Additional analysis of advisor invocation rates,
refinement passes, inference latency, and training
overhead is provided in Appendix~\ref{app:srla_overhead}.

\subsection{CGS Reliability and Threshold Selection}
\label{app:cgs_reliability}

\noindent\textbf{Threshold selection.}
We select a fixed CGS threshold for each domain using
held-out validation sets of 300 MATH Level 4--5 problems
and 300 Magicoder problems, disjoint from both training
and evaluation data. We maximize Youden's J statistic
($\mathrm{TPR}-\mathrm{FPR}$), obtaining $\tau=0.005$
for mathematical reasoning and $\tau=0.002$ for code
generation. For mathematics, the selected threshold has
a 95\% bootstrap confidence interval of $[0.002,0.007]$,
with a 28\% advisor invocation rate, 58.6\% TPR, and
25.1\% FPR on the validation set. The thresholds remain
fixed across benchmarks within each domain.

\noindent\textbf{Error-detection reliability.}
We evaluate CGS by treating incorrect first-pass solutions
as the positive class, triggering advisor intervention when
the average CGS score falls below $\tau$.
Table~\ref{tab:cgs_reliability} reports AUROC, false-positive
rates (FPR), and false-negative rates (FNR) across five
mathematical benchmarks.

\begin{table}[t]
\centering
\caption{
CGS error-detection reliability across mathematical 
reasoning benchmarks.
}
\label{tab:cgs_reliability}
\vspace{.5em}
\small
\setlength{\tabcolsep}{3pt}
\renewcommand{\arraystretch}{1.10}
\begin{tabular}{@{}lccc@{}}
\toprule
\textbf{Benchmark}
& \textbf{AUROC}
& \textbf{FPR (\%)}
& \textbf{FNR (\%)} \\
\midrule
AIME 2024
& 0.85 & 7.69 & 58.82 \\
AIME 2025
& 0.86 & 11.11 & 76.19 \\
AIME 2026
& 0.86 & 7.69 & 52.94 \\
AMC23
& 0.36 & 60.61 & 57.14 \\
MinervaMath
& 0.54 & 9.09 & 89.58 \\
\bottomrule
\end{tabular}
\end{table}

CGS achieves AUROC values of 0.85--0.86 on AIME
2024--2026. Across the pooled AIME benchmarks, CGS
achieves an AUROC of 0.84 [0.76, 0.92], compared with
0.61 [0.48, 0.74] for token entropy, yielding a paired
improvement of +0.23 [0.07, 0.40]. However, performance
is weaker on AMC23 (0.36) and MinervaMath (0.54),
with high false-positive and false-negative rates,
respectively. Across all five benchmarks, the paired
AUROC difference is +0.01 [-0.09, 0.11], indicating
dataset-dependent reliability.

\noindent\textbf{Accuracy--cost trade-off across thresholds.}
We further evaluate different CGS thresholds on pooled
AIME 2024--2026 (90 problems).
Table~\ref{tab:cgs_threshold_sweep} compares SRLA with
CGS-based direct GPT-5.4 routing, using the same gate
for both methods.

\begin{table*}[t]
\centering
\caption{
Accuracy--cost trade-off across CGS thresholds on pooled
AIME 2024--2026 (90 problems). Accuracy is reported in
percent and external API cost in cents per problem.
}
\label{tab:cgs_threshold_sweep}
\vspace{.5em}
\small
\renewcommand{\arraystretch}{1.12}
\begin{tabular*}{\textwidth}{
@{\extracolsep{\fill}}cccccc@{}
}
\toprule
\textbf{Threshold}
& \textbf{Called (\%)}
& \textbf{Recall (\%)}
& \textbf{FPR (\%)}
& \textbf{SRLA Acc./Cost}
& \textbf{Direct Routing Acc./Cost} \\
\midrule
0.002 & 5.6 & 10.3 & 2.0
& 60.0 / 0.036 & 60.0 / 0.144 \\

\textbf{0.005} & \textbf{25.6} & \textbf{48.7}
& \textbf{7.8}
& \textbf{74.4 / 0.140}
& \textbf{74.4 / 0.400} \\

0.008 & 26.7 & 51.3 & 7.8
& 75.6 / 0.192 & 74.4 / 0.566 \\

0.012 & 43.3 & 71.8 & 21.6
& 77.8 / 0.312 & 73.3 / 0.829 \\

0.020 & 64.4 & 94.9 & 41.2
& 76.7 / 0.464 & 70.0 / 1.242 \\
\bottomrule
\end{tabular*}
\end{table*}

At the selected threshold $\tau=0.005$, SRLA achieves
74.4\% accuracy at 0.14 cents per problem, matching
direct routing at approximately 2.9$\times$ lower
external API cost. Increasing the threshold improves
error recall but also increases advisor utilization,
false positives, and API expenditure. Accuracy does
not consistently improve with additional interventions,
as illustrated in Figure~\ref{fig:srla_pareto}.

\noindent\textbf{Error localization.}
We additionally evaluate CGS localization on 17 randomly
selected incorrect first-pass solutions from AIME
2024--2026 and AMC23. An independent LLM (GPT-6.1 Sol)
identifies the first erroneous reasoning step, which is
compared against the lowest-CGS chunk. The highlighted
chunk overlaps the identified error in 13 of 17 cases
(76.47\%). This provides preliminary evidence that
CGS can identify potentially erroneous reasoning
regions, although the small sample and LLM-based
annotations limit the strength of this conclusion.

\subsection{Ablation Studies}
\label{app:srla_ablation}

We conduct additional ablations to evaluate the
contributions of SRLA's training and selective advising
components. We compare SFT-only, DPO-only, never-advice,
always-advice, and entropy-based confidence gating.
All variants use matched model backbones, decoding
configurations, and maximum refinement budgets where
applicable. For entropy-based gating, advisor invocation
rates are matched to SRLA.

\begin{table*}[t]
\centering
\caption{
Ablation results on mathematical reasoning benchmarks.
Each entry reports accuracy (\%) / external API cost
(cents/problem).
}
\label{tab:srla_ablation}
\vspace{.5em}
\small
\setlength{\tabcolsep}{5pt}
\renewcommand{\arraystretch}{1.12}

\resizebox{\textwidth}{!}{%
\begin{tabular}{lccccc}
\toprule
\textbf{Method}
& \textbf{AIME-2024}
& \textbf{AIME-2025}
& \textbf{AIME-2026}
& \textbf{AMC23}
& \textbf{MinervaMath} \\
\midrule

BASE
& 30.00 / 0.00
& 23.33 / 0.00
& 30.00 / 0.00
& 75.00 / 0.00
& 66.18 / 0.00 \\

SFT-only
& 30.00 / 0.00
& 23.33 / 0.00
& 33.33 / 0.00
& 75.00 / 0.00
& 66.91 / 0.00 \\

DPO-only
& 46.70 / 0.00
& 30.00 / 0.00
& 43.33 / 0.00
& 82.50 / 0.00
& 64.34 / 0.00 \\

Never-advice
& 43.33 / 0.00
& 30.00 / 0.00
& 43.33 / 0.00
& 82.50 / 0.00
& 64.71 / 0.00 \\

Always-advice
& 80.00 / 0.68
& 70.00 / 0.76
& 70.00 / 0.70
& 92.50 / 0.70
& 66.50 / 0.42 \\

Confidence Cascade (Entropy)
& 80.00 / 0.20
& 70.00 / 0.30
& 70.00 / 0.40
& 92.50 / 0.60
& 67.65 / 0.10 \\

\midrule

\textbf{SRLA (Full)}
& \textbf{80.00 / 0.14}
& 63.30 / \textbf{0.14}
& \textbf{80.00 / 0.14}
& \textbf{92.50 / 0.40}
& \textbf{71.32 / 0.04} \\

\bottomrule
\end{tabular}%
}
\end{table*}

The results show that SFT-only, DPO-only, and
never-advice variants achieve substantially lower
accuracy than full SRLA on the AIME benchmarks.
Although always-advice and entropy-based gating
achieve higher accuracy on AIME 2025, SRLA
consistently reduces external API expenditure
while maintaining competitive accuracy. These
findings support the effectiveness of combining
preference-optimized reasoning with selective
advisor intervention.

\subsection{Statistical Reliability}
\label{app:srla_statistical}

To assess the robustness of SRLA, we conduct an
additional avg@8 evaluation on AIME 2024--2026 using
eight different random seeds. Table~\ref{tab:srla_avg8}
reports the mean accuracy and standard deviation
across independent runs.

\begin{table}[H]
\centering
\caption{
Statistical reliability of SRLA across eight runs
on AIME benchmarks. Results are mean accuracy
$\pm$ standard deviation (\%).
}
\label{tab:srla_avg8}
\vspace{.5em}
\small
\setlength{\tabcolsep}{12pt}
\renewcommand{\arraystretch}{1.15}

\begin{tabular}{lc}
\toprule
\textbf{Benchmark}
& \textbf{SRLA (avg@8)} \\
\midrule
AIME 2024 & $77.08 \pm 6.53$ \\
AIME 2025 & $60.00 \pm 4.71$ \\
AIME 2026 & $72.92 \pm 5.76$ \\
\bottomrule
\end{tabular}
\end{table}

The standard deviations range from 4.71 to 6.53
percentage points, reflecting variability across
sampling seeds. Compared with single-run GPT-5.4
results, SRLA achieves comparable mean accuracy
on AIME 2024 and higher mean accuracy on
AIME 2025 and AIME 2026 by approximately
6.7 and 12.9 percentage points, respectively.
These results provide additional evidence of
SRLA's performance across independent runs,
although paired statistical significance is not
established by this comparison.

\section{Conclusion}

We introduced SRLA, a selective collaboration framework that combines local reasoning with targeted frontier-model assistance. SRLA trains the local solver to revise failed reasoning trajectories using localized advisor feedback, then uses DPO-CGS to learn a chunk-level policy--reference scoring signal for gating external review. At inference time, the local solver remains responsible for generating and refining solutions, while GPT-5.4 provides targeted feedback only for trajectories flagged for review. Across eleven mathematical reasoning and code-generation settings, SRLA reduced external API cost on every benchmark while matching or exceeding direct GPT-5.4 accuracy on nine. It also outperformed the evaluated refinement baselines on all coding benchmarks and most mathematical benchmarks. 

Beyond cost savings, SRLA suggests a broader design principle: reasoning execution and corrective expertise need not be concentrated in the same model. A small model can remain the primary problem solver while selectively drawing on a stronger model's guidance, rather than delegating the entire task to it. Effective collaboration therefore involves two complementary capabilities: learning how to incorporate external feedback and learning when to seek it. This perspective shifts the focus from the capability of an individual model to the collective capability of a coordinated system. It points toward reasoning architectures that pursue stronger performance not only through larger models, but also through learned coordination---treating frontier expertise as a selectively accessed resource rather than the default engine for every task.

\section*{Acknowledgments}

This work was supported by the IBM–UAlbany CEAIS Seed Grant (1201104-1-102522).

\bibliography{bib}
\bibliographystyle{iclr2027_conference}

\newpage
\appendix

\section{Training and Implementation Details}
\label{app:training_details}

\subsection{Training Data Construction}
\label{sec:training_data}

We construct separate training corpora for mathematical reasoning and code
generation using a \emph{failure-driven} data construction procedure. Our
objective is to train the solver from errors that it actually exhibits during
generation, rather than assuming that a problem is intrinsically difficult or
treating every sampled response as a negative example. This distinction is
important for stochastic language models because repeated generations for the
same input can follow different reasoning trajectories and may alternate
between correct and incorrect outcomes.

Accordingly, we construct the training corpus at the \emph{trajectory level}.
For every generated solver response, we independently determine whether the
resulting solution is correct. Correct generations are excluded from the
failure pool, whereas incorrect generations are retained as genuine solver
failure trajectories. Each retained trajectory is then provided to GPT-5.4
together with the original task. Conditioned on the specific failed
trajectory, GPT-5.4 performs three related functions: it identifies the
erroneous portion of the solver trajectory, provides targeted corrective
feedback explaining how the error should be addressed, and generates a
corrected full solution that follows from the solver's existing reasoning
context while repairing the identified failure.

The resulting supervision is therefore not merely problem-level
teacher-generated data. Each example is anchored to a particular stochastic
solver failure. Multiple incorrect generations of the same problem are kept
as separate training instances because they may contain different reasoning
paths, erroneous intermediate decisions, or failure modes, and consequently
may require different diagnoses, feedback, and corrected solutions.

Algorithm~\ref{alg:failure_data} summarizes the complete data construction
pipeline. Let $\mathcal{D}$ denote the source dataset, $S$ the solver, $A$
the GPT-5.4 advisor, $N$ the target number of unique problems exhibiting an
initial solver failure, and $R$ the total number of solver-generation rounds.
The procedure first identifies a fixed set of problems on which the solver is
observed to fail. It then repeatedly samples the solver on this same problem
set and retains only generations that remain incorrect. Finally, GPT-5.4
processes every retained failure trajectory and produces a localized error
diagnosis, corrective feedback, and a corrected full solution.

\begin{algorithm}[t]
\caption{Failure-Driven Training Data Construction}
\label{alg:failure_data}
\begin{algorithmic}[1]

\Require Dataset $\mathcal{D}$, solver $S$, advisor $A$,
         target problem count $N$, number of generation rounds $R$
\Ensure Training dataset $\mathcal{D}_{\mathrm{train}}$

\State $\mathcal{P} \gets \emptyset$
\State $\mathcal{D}_{\mathrm{fail}} \gets \emptyset$

\Statex
\Statex \Comment{\textbf{Stage 1: Select problems with observed solver failures}}

\For{$x \in \mathcal{D}$}
    \State $y_{\mathrm{init}} \gets S(x)$
    \If{$y_{\mathrm{init}}$ is incorrect}
        \State $\mathcal{P} \gets \mathcal{P} \cup \{x\}$
        \State $\mathcal{D}_{\mathrm{fail}}
        \gets
        \mathcal{D}_{\mathrm{fail}}
        \cup
        \{(x,y_{\mathrm{init}})\}$
    \EndIf
    \If{$|\mathcal{P}| = N$}
        \State \textbf{break}
    \EndIf
\EndFor

\Statex
\Statex \Comment{\textbf{Stage 2: Collect additional genuine failure trajectories}}

\For{$r = 2$ \textbf{to} $R$}
    \For{$x \in \mathcal{P}$}
        \State $y_{\mathrm{init}}^{(r)} \gets S(x)$
        \If{$y_{\mathrm{init}}^{(r)}$ is incorrect}
            \State $\mathcal{D}_{\mathrm{fail}}
            \gets
            \mathcal{D}_{\mathrm{fail}}
            \cup
            \{(x,y_{\mathrm{init}}^{(r)})\}$
        \EndIf
        \Comment{Correct generations are discarded}
    \EndFor
\EndFor

\Statex
\Statex \Comment{\textbf{Stage 3: Construct trajectory-conditioned supervision}}

\State $\mathcal{D}_{\mathrm{train}} \gets \emptyset$

\For{$(x,y_{\mathrm{init}}) \in \mathcal{D}_{\mathrm{fail}}$}

    \State $(e,f,y_{\mathrm{corr}})
    \gets
    A(x,y_{\mathrm{init}})$

    \State $\mathcal{D}_{\mathrm{train}}
    \gets
    \mathcal{D}_{\mathrm{train}}
    \cup
    \{(x,y_{\mathrm{init}},e,f,y_{\mathrm{corr}})\}$

\EndFor

\State \Return $\mathcal{D}_{\mathrm{train}}$

\end{algorithmic}
\end{algorithm}

Here, $e$ denotes the erroneous span or step identified within the failed
solver trajectory, $f$ denotes the corresponding corrective feedback, and
$y_{\mathrm{corr}}$ denotes the corrected full solution generated by GPT-5.4
conditioned on both the original task and the solver's failed trajectory.
Importantly, $y_{\mathrm{corr}}$ is not generated independently from the
problem alone. GPT-5.4 observes the reasoning path already taken by the solver
and constructs a corrected solution in the context of that trajectory. This
preserves the connection between the observed failure, its diagnosis, the
corresponding corrective guidance, and the final repaired reasoning process.

\paragraph{Mathematical reasoning.}
For mathematical reasoning, we use the MATH
dataset~\citep{hendrycks2021measuring} and Qwen3.5-9B as the solver.
We first apply Stage~1 of Algorithm~\ref{alg:failure_data} and continue
generation until we identify $N=1{,}000$ unique problems for which
Qwen3.5-9B produces an incorrect solution. The first incorrect trajectory
for each selected problem is retained, producing an initial collection of
1,000 unique problems and 1,000 observed Qwen3.5-9B failure trajectories.

Because identifying a problem through one failed generation does not imply
that the solver will fail on every subsequent attempt, we perform three
additional independent generations for each of the same 1,000 problems.
Thus, for mathematical reasoning we use $R=4$, corresponding to one initial
generation followed by three additional solver runs. This yields at most
4,000 candidate Qwen3.5-9B trajectories.

Each generation is evaluated independently. When Qwen3.5-9B produces a
correct solution in a particular run, that trajectory is discarded and does
not contribute a negative training example. When the solution is incorrect,
the complete generated trajectory is retained. Across the four rounds,
3,247 of the 4,000 candidate trajectories are verified as incorrect and
retained, whereas 753 trajectories are excluded because the solver reaches
the correct answer. The resulting mathematical failure corpus therefore
contains 3,247 incorrect reasoning trajectories associated with 1,000 unique
MATH problems.

The distinction between problems and trajectories is important. The 3,247
training instances do not represent 3,247 unique mathematical problems.
Instead, many of the 1,000 problems contribute multiple independently
generated failure trajectories. These trajectories are retained separately
because the solver may make different mistakes across repeated runs, such as
choosing different solution strategies, introducing errors at different
reasoning steps, or following different incorrect derivations.

For every retained trajectory, GPT-5.4 receives the original problem
$x_i$ together with the complete failed Qwen3.5-9B trajectory
$y_{\mathrm{init},i}^{(r)}$. Conditioned on this trajectory, GPT-5.4
identifies an erroneous step or span $e_i^{(r)}$, generates corrective
feedback $f_i^{(r)}$, and produces a corrected full solution
$y_{\mathrm{corr},i}^{(r)}$. Because all three outputs are conditioned on the
specific solver attempt, different failures of the same underlying problem
can result in different error diagnoses, different feedback, and different
corrected reasoning trajectories.

The resulting mathematical training corpus is therefore

\begin{equation}
\mathcal{D}_{\mathrm{math}}
=
\left\{
\left(
x_i,
y_{\mathrm{init},i}^{(r)},
e_i^{(r)},
f_i^{(r)},
y_{\mathrm{corr},i}^{(r)}
\right)
\right\},
\end{equation}

where $x_i$ is the original MATH problem,
$y_{\mathrm{init},i}^{(r)}$ is a verified incorrect Qwen3.5-9B trajectory,
$e_i^{(r)}$ is the error identified by GPT-5.4,
$f_i^{(r)}$ is the corresponding corrective feedback, and
$y_{\mathrm{corr},i}^{(r)}$ is the GPT-5.4-generated corrected solution.
In total,

\begin{equation}
|\mathcal{D}_{\mathrm{math}}| = 3{,}247.
\end{equation}

\paragraph{Code generation.}
For code generation, we follow the same failure-driven construction procedure
using the Magicoder dataset~\citep{wei2023magicoder}. The code solver
generates candidate solutions, and each generated program is evaluated
independently according to the task correctness criterion. Only verified
incorrect generations are retained, while successful generations are
discarded rather than being treated as negative examples.

After repeated generation and correctness filtering, we obtain 3,433 incorrect code-generation trajectories. Each retained trajectory is
then processed independently by GPT-5.4. Given the original programming
problem and the failed solver trajectory, GPT-5.4 identifies the relevant
error, produces targeted corrective feedback, and generates a corrected
solution conditioned on the failed attempt. Thus, as in the mathematical
setting, the corrected target is explicitly tied to the particular solver
trajectory rather than generated independently from the original problem.

The resulting code-generation corpus is

\begin{equation}
\mathcal{D}_{\mathrm{code}}
=
\left\{
\left(
x_j,
c_{\mathrm{init},j}^{(r)},
e_j^{(r)},
f_j^{(r)},
c_{\mathrm{corr},j}^{(r)}
\right)
\right\},
\end{equation}

where $x_j$ denotes a programming problem,
$c_{\mathrm{init},j}^{(r)}$ denotes a verified incorrect solver trajectory,
$e_j^{(r)}$ denotes the identified erroneous component,
$f_j^{(r)}$ denotes the advisor feedback, and
$c_{\mathrm{corr},j}^{(r)}$ denotes the corresponding corrected solution
generated by GPT-5.4. The final code-generation corpus contains trajectory-level training instances.

\begin{equation}
|\mathcal{D}_{\mathrm{code}}| = 3{,}433
\end{equation}

trajectory-level training examples. Each example has the general form

\begin{equation}
\boxed{
(x,\,
y_{\mathrm{init}},\,
e,\,
f,\,
y_{\mathrm{corr}})
}
\end{equation}

and captures five linked components: the original task, an observed solver
failure trajectory, the localized error identified within that trajectory,
the corresponding corrective feedback, and a corrected full solution
generated in the context of the failed trajectory.

This construction provides substantially richer supervision than pairing a
problem with an independently generated teacher solution. The model is
explicitly exposed to the transformation

\begin{equation}
y_{\mathrm{init}}
\;\longrightarrow\;
(e,f)
\;\longrightarrow\;
y_{\mathrm{corr}},
\end{equation}

which connects an observed failure to its diagnosis, corrective guidance, and
subsequent repair. This structure directly supports Stage~1
feedback-conditioned SFT, where the local solver is trained to use its
previous trajectory together with the identified error and advisor feedback
to reconstruct the corrected solution.

\paragraph{Prompt construction.}
We formulate Stage~1 supervised fine-tuning as a
\emph{feedback-conditioned trajectory revision task}. Each training example is
constructed from an observed solver failure and consists of a structured
conditioning context together with a corrected target solution generated by the
advisor. In particular, the model is shown the original problem, its previous
incorrect reasoning trajectory, a localized diagnosis of the error, and
trajectory-specific corrective feedback.

The system message instructs the model to act as an expert mathematical
reasoner and informs it that the previous solution contains an error identified
by an external advisor. The user message then provides the original problem
$x$ together with three forms of trajectory-level context:
(i) the complete previous solver trajectory $y_{\mathrm{init}}$,
(ii) the erroneous span $e$ identified within that trajectory, and
(iii) the advisor feedback $f$ explaining how the identified error should be
corrected.

The supervision target, $y_{\mathrm{corr}}$, is also generated by GPT-5.4.
Importantly, GPT-5.4 does not produce this corrected solution independently
from the original problem. Instead, it generates $y_{\mathrm{corr}}$
conditioned on the solver's actual failed trajectory
$y_{\mathrm{init}}$, the identified error $e$, and the corresponding
corrective feedback $f$. The corrected target therefore represents a
trajectory-aware revision of the solver's previous attempt rather than an
unrelated teacher-generated solution to the same problem.

The Stage~1 training instance can therefore be written as
\begin{equation}
\left(
x,\;
y_{\mathrm{init}},\;
e,\;
f
\right)
\longrightarrow
y_{\mathrm{corr}},
\end{equation}
where the tuple on the left constitutes the conditioning context and
$y_{\mathrm{corr}}$ is the advisor-generated corrected reasoning trajectory
used as the supervised target.

Concretely, each model input follows the structure
\begin{quote}
\small
\texttt{Problem:} $x$\\
\texttt{Previous solution:} $y_{\mathrm{init}}$\\
\texttt{Incorrect step:} $e$\\
\texttt{How to fix it:} $f$\\
\texttt{Write the corrected full solution.}
\end{quote}
and the assistant target is the corresponding GPT-5.4-generated corrected
solution $y_{\mathrm{corr}}$, with the final answer enclosed in
\verb|\boxed{}|.

This formulation is intentionally \emph{span-anchored} and
\emph{trajectory-conditioned}. The error diagnosis is tied to a concrete
segment of the solver's own reasoning rather than expressed as generic
problem-level feedback, while the target requires reconstruction of the
complete solution rather than replacement of only the identified erroneous
span. As a result, the model must learn to interpret the localized diagnosis,
incorporate the advisor's correction, preserve valid portions of the previous
trajectory when appropriate, and propagate the correction through the
remaining reasoning steps to obtain a globally coherent solution.

This design provides supervision for a more specific behavior than ordinary
solution imitation. Instead of learning only the mapping from a problem to a
correct answer, the model learns the transformation
\begin{equation}
\left(
y_{\mathrm{init}}, e, f
\right)
\longrightarrow
y_{\mathrm{corr}},
\end{equation}
conditioned on the original problem $x$. Stage~1 therefore trains the solver
to perform feedback-guided reasoning repair: given its own previous failed
attempt and targeted external guidance, it learns to revise that trajectory
into a corrected complete solution.

\paragraph{Model and parameter-efficient fine-tuning.}
We initialize the Stage~1 solver from \texttt{Qwen3.5-9B} and fine-tune it
using Low-Rank Adaptation (LoRA), while keeping the pretrained backbone
parameters frozen. We use LoRA rank $r=16$, scaling parameter $\alpha=32$,
and dropout $0.05$. The complete LoRA configuration, including the target
modules, is reported in Table~\ref{tab:sft_hyperparameters}.

We denote the resulting feedback-trained policy by
$\pi_{\mathrm{sft}}$. Stage~1 is designed to teach the solver a
\emph{feedback-conditioned revision behavior}, rather than simply improving
its ability to independently solve the original problem. For each training
example, the model receives the original problem $x$, its previous incorrect
trajectory $y_{\mathrm{init}}$, the erroneous span $e$ identified by the
advisor, and the corresponding corrective feedback $f$. The supervision
target is the corrected complete trajectory $y_{\mathrm{corr}}$ generated by
GPT-5.4 for that specific failed solver attempt.

Formally, we define the conditioning context as
\begin{equation}
z = (x, y_{\mathrm{init}}, e, f),
\end{equation}
and optimize the standard autoregressive negative log-likelihood of the
corrected target:
\begin{equation}
\mathcal{L}_{\mathrm{SFT}}
=
-\sum_{t=1}^{|y_{\mathrm{corr}}|}
\log
\pi_{\mathrm{sft}}
\left(
y_{\mathrm{corr},t}
\mid
z,
y_{\mathrm{corr},<t}
\right).
\end{equation}
Thus, the model is trained to map an observed failure trajectory and its
associated corrective information to a revised full solution. Supervision is
applied to the GPT-5.4-generated corrected trajectory, while the original
problem, previous solver trajectory, localized error span, and advisor
feedback are provided as conditioning context.

\paragraph{Optimization details.}
We train the LoRA parameters for five epochs using AdamW with an initial
learning rate of $2\times10^{-4}$ and a cosine learning-rate schedule with
50 warm-up steps. We use a per-device batch size of 1 and gradient
accumulation over 8 steps, yielding an effective batch size of 8 examples per
device. The feedback corpus is randomly partitioned into 90\% training and
10\% validation subsets using a fixed seed of 42. Model evaluation and
checkpointing are performed every 50 optimization steps, and the checkpoint
with the best validation performance is retained as the final Stage~1 model.
All training experiments are conducted on a GPU computing cluster equipped
with NVIDIA A100 GPUs, each providing 80~GB of GPU memory, with approximately
1~TB of available storage.

Table~\ref{tab:sft_hyperparameters} summarizes the complete Stage~1 training
configuration.

\begin{table}[t]
\centering
\small
\caption{
Training configuration for Stage~1 span-anchored feedback-conditioned SFT.
}
\label{tab:sft_hyperparameters}
\setlength{\tabcolsep}{6pt}
\renewcommand{\arraystretch}{1.08}
\begin{tabular}{ll}
\toprule
\textbf{Hyperparameter} & \textbf{Value} \\
\midrule
LoRA rank $r$ & 16 \\
LoRA $\alpha$ & 32 \\
LoRA dropout & 0.05 \\
Training epochs & 5 \\
Per-device batch size & 1 \\
Gradient accumulation steps & 8 \\
Effective batch size per device & 8 \\
Learning rate & $2\times10^{-4}$ \\
Optimizer & AdamW \\
Learning-rate schedule & Cosine decay \\
Warm-up steps & 50 \\
Maximum sequence length & 2,048 \\
Numerical precision & bfloat16 \\
Gradient checkpointing & Enabled \\
Evaluation interval & Every 50 optimization steps \\
Checkpoint interval & Every 50 optimization steps \\
Train/validation split & 90\% / 10\% \\
Split seed & 42 \\
Checkpoint selection & Best validation checkpoint \\
\bottomrule
\end{tabular}
\end{table}

\paragraph{Role in subsequent stages.}
Stage~1 provides the feedback-following capability required by the subsequent
SRLA pipeline. During selective collaboration, the frontier model serves as
an advisor rather than directly replacing the local solver. The local model
must therefore be able to interpret an identified reasoning error and its
associated feedback, relate that information to its existing trajectory, and
use it to construct a corrected continuation or revised solution.
Training $\pi_{\mathrm{sft}}$ on trajectory-conditioned correction examples
provides this capability before preference optimization is introduced.

The Stage~1 checkpoint also serves as the foundation for Stage~2.
Specifically, the DPO-CGS policy is initialized from
$\pi_{\mathrm{sft}}$, so preference optimization begins from a model that has
already learned how to incorporate localized advisor feedback. At the same
time, a frozen copy of $\pi_{\mathrm{sft}}$ is retained as the reference
policy. Chunk-level CGS values are subsequently defined using
policy--reference log-likelihood differences with respect to this frozen
Stage~1 model. Consequently, Stage~1 serves two complementary purposes: it
provides the behavioral initialization for feedback-aware preference
optimization and establishes the reference distribution used to quantify
subsequent policy improvements.

\subsection{Chunk-level Preference Data Construction}
\label{app:cgs_data}

Stage~2 constructs chunk-level preference supervision from the
trajectory-level corpus produced in Stage~1. Each Stage~1 training instance has
the form
\begin{equation}
    (x,y_{\mathrm{init}},e,f,y_{\mathrm{corr}}),
\end{equation}
where $x$ is the input problem, $y_{\mathrm{init}}$ is a verified incorrect
solver trajectory, $e$ is the advisor-identified error span, $f$ is the
corresponding corrective feedback, and $y_{\mathrm{corr}}$ is the
GPT-5.4-generated corrected trajectory.

\paragraph{Chunk-level preference construction.}
For each Stage~1 example, we construct a preference pair around the
advisor-identified error. Let $c_k^{-}$ denote the chunk of
$y_{\mathrm{init}}$ containing the error span $e$, and let
$y_{\mathrm{init},<k}$ denote the reasoning prefix preceding that chunk. We
define the shared conditioning context as
\begin{equation}
    z_k = (x,y_{\mathrm{init},<k}).
\end{equation}
The original erroneous chunk is used as the rejected response,
\begin{equation}
    c_k^{-}=y_{\mathrm{init},k},
\end{equation}
while $c_k^{+}$ denotes the corrected reasoning corresponding to the same
error location. Both responses are evaluated under the same problem and
preceding reasoning context, yielding the preference triplet
\begin{equation}
    (z_k,c_k^{+},c_k^{-}).
\end{equation}

Preference instances are retained only when the corrected and failed reasoning
can be aligned under a valid shared context. This ensures that the DPO
objective compares preferred and rejected reasoning continuations conditioned
on the same problem and reasoning prefix:
\begin{equation}
    \pi_{\theta}(c_k^{+}\mid z_k)
    \quad \text{versus} \quad
    \pi_{\theta}(c_k^{-}\mid z_k).
\end{equation}
The resulting preference signal is therefore tied to the localized reasoning
error identified in Stage~1 while controlling for the preceding reasoning
context. The complete collection of preference triplets is denoted by
$\mathcal{D}_{\mathrm{pref}}$.

\paragraph{Mathematical reasoning.}
For mathematical reasoning, Stage~2 starts from the 3,247 trajectory-level
examples in $\mathcal{D}_{\mathrm{math}}$. Each example contains a verified
incorrect Qwen3.5-9B trajectory, an advisor-identified error span, corrective
feedback, and the corresponding GPT-5.4-generated corrected trajectory. We
identify the chunk containing the annotated error and construct the
preferred--rejected pair using the shared context defined above. Examples for
which a valid aligned preference pair cannot be established are excluded from
the Stage~2 preference corpus.

\paragraph{Code generation.}
For code generation, we apply the same construction to the 3,433
trajectory-level examples in $\mathcal{D}_{\mathrm{code}}$. Each example
contains a verified failed code-generation trajectory, an advisor-identified
error span, corrective feedback, and the corresponding corrected trajectory.
The erroneous chunk containing the identified failure is used as
$c_k^{-}$, while the aligned corrected reasoning is used as $c_k^{+}$ under
the same conditioning context $z_k$. As in the mathematical setting, examples
without a valid shared-context alignment are excluded.

\paragraph{Training data generation cost for mathematical reasoning and code generation.}
The one-time GPT-5.4 cost for constructing the SRLA training data is summarized
in Table~\ref{tab:data-generation-cost}. GPT-5.4 is used during data
construction for correctness judgment, error localization, corrective
feedback, and the preference-data preparation procedure. These costs are
incurred only once and are therefore amortized across subsequent evaluations
and deployments.

The total data-construction cost is \$11.76 for mathematical reasoning and
\$13.10 for code generation, for a combined cost of \$24.86. Together with
selective advisor invocation at inference time, this limits SRLA's dependence
on the frontier model to targeted supervision during training and selectively
triggered feedback during deployment.

\subsection{DPO-CGS Training and Implementation Details}
\label{app:cgs_details}

\paragraph{Preference optimization.}
We initialize the Stage~2 policy $\pi_{\theta}$ from the Stage~1 checkpoint
$\pi_{\mathrm{sft}}$ and keep a frozen copy of $\pi_{\mathrm{sft}}$ as the
reference policy throughout preference optimization. The policy is trained on
the chunk-level preference triplets in $\mathcal{D}_{\mathrm{pref}}$ using
Direct Preference Optimization (DPO).

For each triplet $(z_k,c_k^{+},c_k^{-})$, DPO increases the relative
likelihood of the preferred chunk $c_k^{+}$ over the rejected chunk
$c_k^{-}$ with respect to the frozen Stage~1 reference model. The resulting
preference-optimized policy is denoted $\pi_{\mathrm{cgs}}$.

\paragraph{CGS computation.}
Chunk-level Guided Scoring (CGS) compares the likelihood assigned to a
reasoning chunk by $\pi_{\mathrm{cgs}}$ with that assigned by the frozen
reference policy $\pi_{\mathrm{sft}}$. Both likelihoods are evaluated by
teacher forcing over the same reasoning prefix, and the token-level
log-likelihood difference is normalized by chunk length.

Using the same $\pi_{\mathrm{sft}}$ as the reference during both DPO training
and CGS computation keeps the policy--reference comparison consistent between
preference optimization and the adaptive advisor invocation procedure used at
inference time.

Table~\ref{tab:dpo-cgs-hyperparameters} summarizes the Stage~2 configuration.

\begin{table}[ht]
\centering
\small
\caption{Estimated GPT-5.4 API cost for SRLA training-data generation.}
\label{tab:data-generation-cost}
\setlength{\tabcolsep}{6pt}
\renewcommand{\arraystretch}{1.12}
\vspace{.5em}
\begin{tabular}{llcc}
\toprule
\textbf{Stage} & \textbf{Purpose} & \textbf{Math} & \textbf{Code} \\
\midrule
Trajectory collection
& Correctness judgment
& \$4.87 & \$5.15 \\

Trajectory annotation
& Error localization and feedback
& \$3.25 & \$3.45 \\

Preference construction
& Chunk-level preference preparation
& \$3.64 & \$4.50 \\
\midrule
\textbf{Total}
&
& \$11.76 & \$13.10 \\
\midrule
\multicolumn{2}{l}{\textbf{Combined total}}
& \multicolumn{2}{c}{\textbf{\$24.86}} \\
\bottomrule
\end{tabular}
\end{table}

\begin{table}[ht]
\centering
\small
\caption{Hyperparameters for DPO-CGS training.}
\label{tab:dpo-cgs-hyperparameters}
\setlength{\tabcolsep}{8pt}
\renewcommand{\arraystretch}{1.12}
\vspace{.5em}
\begin{tabular}{lc}
\toprule
\textbf{Hyperparameter} & \textbf{Value} \\
\midrule
$\beta$                 & 0.1 \\
Learning rate           & $5 \times 10^{-7}$ \\
Weight decay            & 0.01 \\
Epochs                  & 3 \\
Batch size              & 1 \\
Warmup ratio            & 0.1 \\
LR schedule             & Cosine \\
Max sequence length     & 512 \\
LoRA rank ($r$)         & 16 \\
LoRA alpha ($\alpha$)   & 32 \\
Chunk size (tokens)     & 50 \\
\bottomrule
\end{tabular}
\end{table}

\subsection{Inference Hyperparameters}
\label{app:inference_hyperparameters}

Table~\ref{tab:inference-hyperparameters} summarizes the inference
configurations used for mathematical reasoning and code-generation tasks.

\begin{table}[ht]
\centering
\small
\caption{Inference hyperparameters for SRLA on mathematical reasoning and
code-generation tasks.}
\label{tab:inference-hyperparameters}
\setlength{\tabcolsep}{7pt}
\renewcommand{\arraystretch}{1.12}
\vspace{.5em}
\begin{tabular}{lcc}
\toprule
\textbf{Hyperparameter} & \textbf{Math} & \textbf{Code} \\
\midrule
Max generation tokens   & 20{,}000 & 4{,}096 \\
Max advisor tokens      & 500 & 500 \\
Chunk size (tokens)     & 50 & 50 \\
CGS gate threshold      & 0.005 & 0.002 \\
Max loops               & 3 & 3 \\
\bottomrule
\end{tabular}
\end{table}

\subsection{SRLA Inference Prompt Templates}
\label{app:prompts}

This section provides the prompt templates used during SRLA inference for
mathematical reasoning. The inference pipeline uses three prompt types:
(i) initial local solver generation before advisor intervention,
(ii) frontier-advisor diagnosis when the CGS gate is activated, and
(iii) feedback-conditioned solver revision after advisor intervention.
Variables enclosed in braces, such as \texttt{\{problem\}}, are populated
dynamically at inference time.

\paragraph{Initial solver generation.}
Before any advisor intervention, the local solver generates the solution
incrementally, one reasoning step at a time. At each step, the solver is
conditioned on the original problem and the reasoning trajectory accumulated
so far.

\begin{promptbox}[title={Prompt 1: Initial Solver Generation}]
[SYSTEM]
You are an expert math problem solver.
Solve the problem step by step.

When done, put your final answer in \boxed{}.

[USER]
Problem:
{problem}

Solution so far:
{accumulated}

Write Step {step_num}:
\end{promptbox}

\paragraph{Frontier-advisor diagnosis.}
When the CGS gate is activated, GPT-5.4 receives the original problem, the
complete solver-generated solution, and the lowest-scoring reasoning chunk.
The complete trajectory remains available to the advisor so that its diagnosis
is not restricted to the chunk identified by CGS. The lowest-scoring chunk
serves only as an additional localization cue. The advisor identifies the
erroneous span and provides concise corrective feedback in a machine-readable
JSON format.

\begin{promptbox}[title={Prompt 2: Frontier-Advisor Diagnosis}]
[SYSTEM]
You are an expert math competition advisor.

You will receive:
1. A mathematical problem,
2. A complete solution generated by the solver, and
3. A suspicious reasoning chunk identified by the reliability mechanism.

Review the complete solution. The suspicious chunk is provided only as a
localization cue and may not contain the actual error.

Your tasks:
1. Identify the incorrect reasoning step in the complete solution.
2. Quote the corresponding erroneous span exactly.
3. Provide concise corrective feedback explaining the error and how it
   should be corrected.

Respond ONLY with valid JSON:

{
  "highlighted_error": "<exact quote of the erroneous step>",
  "feedback": "<concise explanation of the error and correction>"
}

[USER]
Problem:
{problem}

Suspicious chunk:
{worst_chunk}

Complete solution:
{solution}

Respond ONLY with JSON:
\end{promptbox}

\paragraph{Feedback-conditioned solver revision.}
After the advisor identifies an error, the local solver is conditioned on the
original problem, its previous reasoning trajectory, the advisor-highlighted
error span, and the corresponding corrective feedback. The solver then performs
a new complete solve using this localized guidance, following the
self-correction behavior learned during Stage~1.

\begin{promptbox}[title={Prompt 3: Feedback-Conditioned Solver Revision}]
[SYSTEM]
You are an expert math problem solver.
Your previous solution contains an error identified by the advisor.

Use the identified error and corrective feedback to revise your reasoning
and produce a corrected solution.

When done, put your final answer in \boxed{}.

[USER]
Problem:
{problem}

Previous solution:
{previous_solution}

Highlighted error:
{highlighted_error}

Corrective feedback:
{feedback}

Write the corrected solution:
\end{promptbox}

These prompts correspond directly to the adaptive inference procedure described
in Section~\ref{sec:stage3_adaptive}. Prompt~1 supports local step-wise
reasoning before external intervention. When the CGS gate opens, Prompt~2 is
used to obtain a localized diagnosis from GPT-5.4. The returned
\texttt{highlighted\_error} and \texttt{feedback} fields are then incorporated
into Prompt~3 together with the solver's previous trajectory. The local solver
performs the subsequent correction, while the frontier model remains in the
advisor role.

\section{Additional Experimental Setup Details}\label{app:exp_setup}

\subsection{Additional Benchmark Details}\label{app:benchmark_details}

We evaluate SRLA on a diverse collection of mathematical reasoning and
code-generation benchmarks. The benchmarks vary substantially in task
difficulty and evaluation format, allowing us to examine the behavior of
selective advisor invocation across both symbolic reasoning and executable
program synthesis.

\paragraph{Mathematical reasoning.}

\textbf{AIME 2024, AIME 2025, and AIME 2026}
are problems from the American Invitational Mathematics Examination
(AIME)~\citep{aime24,aime25,aime26}. AIME consists of challenging
competition-level mathematics problems covering areas such as algebra,
geometry, number theory, and combinatorics. Each problem requires a numerical
answer, making these benchmarks suitable for evaluating exact mathematical
reasoning.

\textbf{AMC23}~\citep{mathai2023amc} contains problems from the
American Mathematics Competitions. Compared with AIME, AMC problems generally
cover a broader range of competition mathematics and provide an additional
evaluation setting for measuring mathematical reasoning across different
difficulty levels.

\textbf{MinervaMath}~\citep{lewkowycz2022solving} is a mathematical
reasoning benchmark containing problems that span multiple areas of
mathematics. It evaluates a model's ability to produce correct solutions to
mathematically diverse problems rather than focusing on a single competition
format.

\paragraph{Code generation.}

\textbf{HumanEval}~\citep{chen2021evaluating} evaluates functional code
generation from natural-language function specifications. Generated programs
are executed against unit tests, and a solution is considered correct when it
passes the corresponding test suite.

\textbf{MBPP}~\citep{austin2021program} contains short programming problems
described in natural language together with test cases. The benchmark
primarily evaluates the ability of a model to synthesize small programs that
satisfy the requested functionality.

\textbf{CodeContests}~\citep{li2022competition} contains competitive
programming problems that typically require more complex algorithmic reasoning
than short function-generation benchmarks. Solutions must infer an appropriate
algorithm from the problem statement and produce executable code that satisfies
the associated test cases.

\textbf{LeetCode}~\citep{xia2025leetcodedataset} provides algorithmic coding
problems organized by difficulty. We evaluate the Easy, Medium, and Hard
subsets separately in order to study how SRLA behaves as problem difficulty
increases. As with the other code-generation benchmarks, generated solutions
are evaluated through execution against the corresponding test cases.

\subsection{Additional Baseline Details}\label{app:baseline_details}

Table~\ref{tab:method-comparison} summarizes the main technical differences between SRLA and the evaluated baselines. BASE performs only local inference, while Self-Refine, Reflexion, and CRITIC improve the local solver through iterative refinement without using an external advisor. REFINER and RL-Tango incorporate external guidance, but invoke it as part of their  refinement procedure rather than selectively based on the reliability of the generated trajectory. Direct GPT-5.4 inference instead relies entirely on the frontier model. In contrast, SRLA keeps the local model as the primary solver and selectively invokes the frontier advisor only when the CGS-based gate indicates
that external feedback is needed, thereby limiting external API usage.

\begin{table*}[!htbp]
\centering
\small
\setlength{\tabcolsep}{5pt}
\renewcommand{\arraystretch}{1.15}
\caption{
Technical comparison of SRLA against baselines. SRLA is the only method that combines local reasoning
with selective frontier advisor invocation driven by a learned confidence gate.
}
\resizebox{\textwidth}{!}{
\begin{tabular}{lcccccccc}
\toprule
\textbf{Property}
& \textbf{BASE}
& \textbf{Self-Refine}
& \textbf{Reflexion}
& \textbf{CRITIC}
& \textbf{REFINER}
& \textbf{RL-Tango}
& \textbf{GPT-5.4}
& \textbf{SRLA} \\
\midrule

Solver model
& Local
& Local
& Local
& Local
& Local
& Local
& Frontier
& Local \\

Iterative refinement
& \texttimes
& \checkmark
& \checkmark
& \checkmark
& \checkmark
& \checkmark
& \texttimes
& \checkmark \\

External critic/advisor
& \texttimes
& \texttimes
& \texttimes
& \texttimes
& \checkmark
& \checkmark
& \texttimes
& \checkmark \\

Selective invocation
& \texttimes
& \texttimes
& \texttimes
& \texttimes
& \texttimes
& \texttimes
& \texttimes
& \checkmark \\

Requires critic training
& \texttimes
& \texttimes
& \texttimes
& \texttimes
& \checkmark
& \texttimes
& \texttimes
& \texttimes \\

External API cost
& None
& None
& None
& None
& Every call
& Every call
& Every call
& Selective \\

\bottomrule
\end{tabular}
}
\label{tab:method-comparison}
\end{table*}

\section{Additional Experimental Results}

\subsection{With Domain-Specific Solvers}

To examine whether SRLA generalizes beyond Qwen3.5-9B, we further evaluate the
framework with domain-specialized 7B solvers. For mathematical reasoning, we
use Qwen2.5-Math-7B-Instruct as the local solver, while for code generation we
use Qwen2.5-Coder-7B-Instruct. Tables~\ref{tab:SRLA-math7b} and
\ref{tab:SRLA-coder-coding} report the corresponding results. These experiments
test whether the selective advisor mechanism remains effective when applied to
different local solver backbones and task-specific model families.

\noindent\textbf{Qwen2.5-Math-7B-Instruct.}
Table~\ref{tab:SRLA-math7b} evaluates SRLA with
Qwen2.5-Math-7B-Instruct as the local solver. SRLA consistently improves over
the unrefined solver and all refinement baselines across the five mathematical
reasoning benchmarks. On AIME 2024, AIME 2025, and AIME 2026, SRLA reaches
40.00\%, 36.67\%, and 36.67\% accuracy, respectively, compared with at most
20.00\%, 23.33\%, and 23.33\% among the refinement baselines. Similar gains
are observed on AMC23 and MinervaMath, where SRLA achieves 65.00\% and
58.09\%, respectively. Although direct GPT-5.4 remains more accurate in this
setting, SRLA substantially improves the local solver while requiring
considerably less external API inference.

\noindent\textbf{Qwen2.5-Coder-7B-Instruct.}
Table~\ref{tab:SRLA-coder-coding} reports results with
Qwen2.5-Coder-7B-Instruct as the local code-generation solver. SRLA
outperforms all evaluated refinement baselines across all six coding
benchmarks. The largest gain occurs on MBPP, where SRLA achieves 75.49\%
accuracy compared with 43.33\% for the strongest refinement baseline, an
improvement of 32.16 percentage points. SRLA also achieves 95.73\% on
HumanEval, 28.80\% on CodeContests, and 83.00\%, 61.00\%, and 28.00\% on
LeetCode Easy, Medium, and Hard, respectively. Compared with direct GPT-5.4,
SRLA achieves higher accuracy on HumanEval, MBPP, and LeetCode Easy, while
GPT-5.4 remains stronger on CodeContests, LeetCode Medium, and LeetCode Hard.
SRLA nevertheless uses equal or lower external API cost across all six
benchmarks.

\noindent\textbf{Cross-solver consistency.}
Together with the Qwen3.5-9B results, these experiments show that SRLA remains
effective across different local solver backbones. With
Qwen2.5-Math-7B-Instruct, SRLA primarily improves the local solver while
remaining below direct GPT-5.4, whereas with Qwen2.5-Coder-7B-Instruct it
matches or exceeds GPT-5.4 on several benchmarks. This provides additional
evidence that the selective collaboration mechanism is not tied to a single
solver architecture.

\begin{table*}[t]
\centering
\caption{
Mathematical reasoning performance with Qwen2.5-Math-7B-Instruct as the local
solver and GPT-5.4 as the frontier advisor. We report accuracy (\%) and
external API cost in U.S. cents per problem. Methods are grouped by whether
they rely solely on local inference, use external guidance, or directly invoke
the frontier model. Bold denotes the highest accuracy and, among methods using
an external model, the lowest API cost for each benchmark. ``--'' indicates no
external API cost.
}
\label{tab:SRLA-math7b}
\vspace{.5em}
\small
\setlength{\tabcolsep}{3.0pt}
\renewcommand{\arraystretch}{1.10}

\begin{tabular}{lcccccccccc}
\toprule
& \multicolumn{2}{c}{\textbf{AIME 2024}}
& \multicolumn{2}{c}{\textbf{AIME 2025}}
& \multicolumn{2}{c}{\textbf{AIME 2026}}
& \multicolumn{2}{c}{\textbf{AMC23}}
& \multicolumn{2}{c}{\textbf{MinervaMath}} \\
\cmidrule(lr){2-3}
\cmidrule(lr){4-5}
\cmidrule(lr){6-7}
\cmidrule(lr){8-9}
\cmidrule(lr){10-11}

\textbf{Method}
& \textbf{Acc. $\uparrow$} & \textbf{Cost $\downarrow$}
& \textbf{Acc. $\uparrow$} & \textbf{Cost $\downarrow$}
& \textbf{Acc. $\uparrow$} & \textbf{Cost $\downarrow$}
& \textbf{Acc. $\uparrow$} & \textbf{Cost $\downarrow$}
& \textbf{Acc. $\uparrow$} & \textbf{Cost $\downarrow$} \\
\midrule

\multicolumn{11}{l}{\textit{Local-only baselines}} \\[-2pt]

BASE
& 13.33 & --
& 10.00 & --
& 6.70 & --
& 47.50 & --
& 21.00 & -- \\

Self-Refine
& 13.33 & --
& 10.00 & --
& 6.70 & --
& 50.00 & --
& 7.40 & -- \\

Reflexion
& 16.67 & --
& 6.70 & --
& 6.70 & --
& 47.50 & --
& 39.00 & -- \\

CRITIC
& 16.67 & --
& 16.67 & --
& 10.00 & --
& 40.00 & --
& 37.50 & -- \\

\midrule
\multicolumn{11}{l}{\textit{External-guidance baselines}} \\[-2pt]

REFINER
& 20.00 & 0.74
& 20.00 & 0.78
& 23.33 & 0.85
& 55.00 & 0.62
& 47.05 & 0.53 \\

RL-Tango
& 20.00 & 0.96
& 23.33 & 0.91
& 20.00 & 0.99
& 52.50 & 0.94
& 47.79 & 0.67 \\

\midrule
\multicolumn{11}{l}{\textit{Frontier-model direct inference}} \\[-2pt]

GPT-5.4
& \textbf{76.67} & 1.44
& \textbf{53.30} & 1.84
& \textbf{60.00} & 1.88
& \textbf{92.50} & 0.88
& \textbf{76.50} & 0.47 \\

\midrule
\multicolumn{11}{l}{\textit{Ours}} \\[-2pt]

\textbf{SRLA}
& 40.00 & \textbf{0.41}
& 36.67 & \textbf{0.41}
& 36.67 & \textbf{0.42}
& 65.00 & \textbf{0.39}
& 58.09 & \textbf{0.35} \\

\bottomrule
\end{tabular}%
\end{table*}

\begin{table*}[t]
\centering
\caption{
Code-generation performance with Qwen2.5-Coder-7B-Instruct as the local solver
and GPT-5.4 as the frontier advisor. We report accuracy (\%) and external API
cost in U.S. cents per problem. Methods are grouped by whether they rely solely
on local inference, use external guidance, or directly invoke the frontier
model. Bold denotes the highest accuracy and, among methods using an external
model, the lowest API cost for each benchmark. ``--'' indicates no external
API cost.
}
\label{tab:SRLA-coder-coding}
\vspace{.5em}
\scriptsize
\setlength{\tabcolsep}{3.0pt}
\renewcommand{\arraystretch}{1.10}

\resizebox{\textwidth}{!}{%
\begin{tabular}{lcccccccccccc}
\toprule
& \multicolumn{2}{c}{\textbf{HumanEval}}
& \multicolumn{2}{c}{\textbf{MBPP}}
& \multicolumn{2}{c}{\textbf{CodeContests}}
& \multicolumn{2}{c}{\textbf{LeetCode Easy}}
& \multicolumn{2}{c}{\textbf{LeetCode Medium}}
& \multicolumn{2}{c}{\textbf{LeetCode Hard}} \\
\cmidrule(lr){2-3}
\cmidrule(lr){4-5}
\cmidrule(lr){6-7}
\cmidrule(lr){8-9}
\cmidrule(lr){10-11}
\cmidrule(lr){12-13}

\textbf{Method}
& \textbf{Acc. $\uparrow$} & \textbf{Cost $\downarrow$}
& \textbf{Acc. $\uparrow$} & \textbf{Cost $\downarrow$}
& \textbf{Acc. $\uparrow$} & \textbf{Cost $\downarrow$}
& \textbf{Acc. $\uparrow$} & \textbf{Cost $\downarrow$}
& \textbf{Acc. $\uparrow$} & \textbf{Cost $\downarrow$}
& \textbf{Acc. $\uparrow$} & \textbf{Cost $\downarrow$} \\
\midrule

\multicolumn{13}{l}{\textit{Local-only baselines}} \\[-2pt]

BASE
& 86.59 & --
& 6.23 & --
& 9.10 & --
& 74.00 & --
& 52.00 & --
& 22.00 & -- \\

Self-Refine
& 88.41 & --
& 15.95 & --
& 4.55 & --
& 70.00 & --
& 57.00 & --
& 27.00 & -- \\

Reflexion
& 88.41 & --
& 20.23 & --
& 0.00 & --
& 74.00 & --
& 55.00 & --
& 26.00 & -- \\

CRITIC
& 92.07 & --
& 16.73 & --
& 6.06 & --
& 77.00 & --
& 60.00 & --
& 25.00 & -- \\

\midrule
\multicolumn{13}{l}{\textit{External-guidance baselines}} \\[-2pt]

REFINER
& 88.41 & 0.34
& 43.32 & 0.07
& 26.06 & 0.48
& 80.00 & 0.16
& 60.00 & 0.22
& 26.00 & 0.28 \\

RL-Tango
& 87.20 & 0.40
& 43.33 & 0.10
& 24.24 & 0.52
& 79.00 & 0.18
& 57.00 & 0.18
& 26.00 & 0.32 \\

\midrule
\multicolumn{13}{l}{\textit{Frontier-model direct inference}} \\[-2pt]

GPT-5.4
& 94.50 & 0.18
& 66.50 & \textbf{0.06}
& \textbf{42.40} & 0.44
& 82.00 & \textbf{0.12}
& \textbf{73.00} & 0.19
& \textbf{69.00} & 0.29 \\

\midrule
\multicolumn{13}{l}{\textit{Ours}} \\[-2pt]

\textbf{SRLA}
& \textbf{95.73} & \textbf{0.13}
& \textbf{75.49} & \textbf{0.06}
& 28.80 & \textbf{0.32}
& \textbf{83.00} & \textbf{0.12}
& 61.00 & \textbf{0.16}
& 28.00 & \textbf{0.22} \\

\bottomrule
\end{tabular}%
}
\end{table*}

\subsection{Advisor Utilization and Computational Overhead}
\label{app:srla_overhead}

\noindent\textbf{Advisor invocation and refinement statistics.}
Table~\ref{tab:srla_advisor_stats} reports advisor invocation
rates and average solver passes across all eleven benchmarks.
Invocation rates range from 9.56--57.50\% on mathematics
and 3.05--66.67\% on code generation, with 1.10--1.60
and 1.07--2.73 average solver passes, respectively.
The initial solution counts as one pass, while subsequent
passes correspond to refinement attempts.

\begin{table}[H]
\centering
\caption{
Advisor invocation and refinement statistics across
eleven benchmarks. Passes include the initial solution.
}
\label{tab:srla_advisor_stats}
\vspace{.5em}
\small
\setlength{\tabcolsep}{10pt}
\renewcommand{\arraystretch}{1.15}

\begin{tabular}{llcc}
\toprule
\textbf{Domain}
& \textbf{Benchmark}
& \textbf{Called (\%)}
& \textbf{Avg. Passes} \\
\midrule

\multirow{5}{*}{Math}
& AIME 2024 & 26.67 (8/30) & 1.53 \\
& AIME 2025 & 20.00 (6/30) & 1.40 \\
& AIME 2026 & 30.00 (9/30) & 1.60 \\
& AMC23 & 57.50 (23/40) & 1.60 \\
& MinervaMath & 9.56 (26/272) & 1.10 \\

\midrule

\multirow{6}{*}{Code}
& HumanEval & 3.05 (5/164) & 1.07 \\
& MBPP & 23.74 (61/257) & 1.54 \\
& CodeContests & 66.67 (44/66) & 2.73 \\
& LeetCode Easy & 22.00 (22/100) & 1.62 \\
& LeetCode Medium & 49.00 (49/100) & 2.19 \\
& LeetCode Hard & 60.00 (60/100) & 2.50 \\

\bottomrule
\end{tabular}
\end{table}

\noindent\textbf{Inference cost, latency, and training overhead.}
Table~\ref{tab:srla_compute_cost} compares SRLA with
direct GPT-5.4 inference. SRLA reduces average external
API expenditure from 1.30 to 0.17 cents/problem on
mathematics and from 0.21 to 0.14 cents/problem on code
generation. However, additional local reasoning,
CGS scoring, and refinement increase average inference
latency from 7.7 to 533 seconds on mathematics and
from 2.3 to 190 seconds on code generation.

\begin{table}[H]
\centering
\caption{
External API cost, latency, and training overhead
averaged across mathematical reasoning and code
generation benchmarks.
}
\label{tab:srla_compute_cost}
\vspace{.5em}
\small
\setlength{\tabcolsep}{9pt}
\renewcommand{\arraystretch}{1.15}

\begin{tabular}{lcccc}
\toprule
& \multicolumn{2}{c}{\textbf{Mathematics}}
& \multicolumn{2}{c}{\textbf{Code}} \\
\cmidrule(lr){2-3}
\cmidrule(lr){4-5}

\textbf{Metric}
& \textbf{GPT-5.4}
& \textbf{SRLA}
& \textbf{GPT-5.4}
& \textbf{SRLA} \\
\midrule

GPT output tokens/call
& 912 & 112 & 199 & 57 \\

API cost (cents/problem)
& 1.30 & 0.17 & 0.21 & 0.14 \\

Latency (s/problem)
& 7.7 & 533 & 2.3 & 190 \\

Training (A100 GPU-hours)
& -- & $\sim$10 & -- & $\sim$8 \\

Data construction (\$)
& -- & 11.76 & -- & 13.10 \\

\bottomrule
\end{tabular}

\vspace{.5em}
\end{table}

\noindent\textbf{Deployment considerations.}
SRLA requires approximately 18 A100 GPU-hours for
one-time training and \$24.86 in data-construction API
costs across both domains. Although these expenses can
be amortized across queries, SRLA incurs additional
local inference overhead. Thus, its primary advantage
is reduced external API expenditure rather than
lower end-to-end latency or total computational cost.

\subsection{Qualitative Examples}
\label{sec:qualitative_examples}

\begin{figure}[t]
    \centering
    \includegraphics[width=\linewidth]{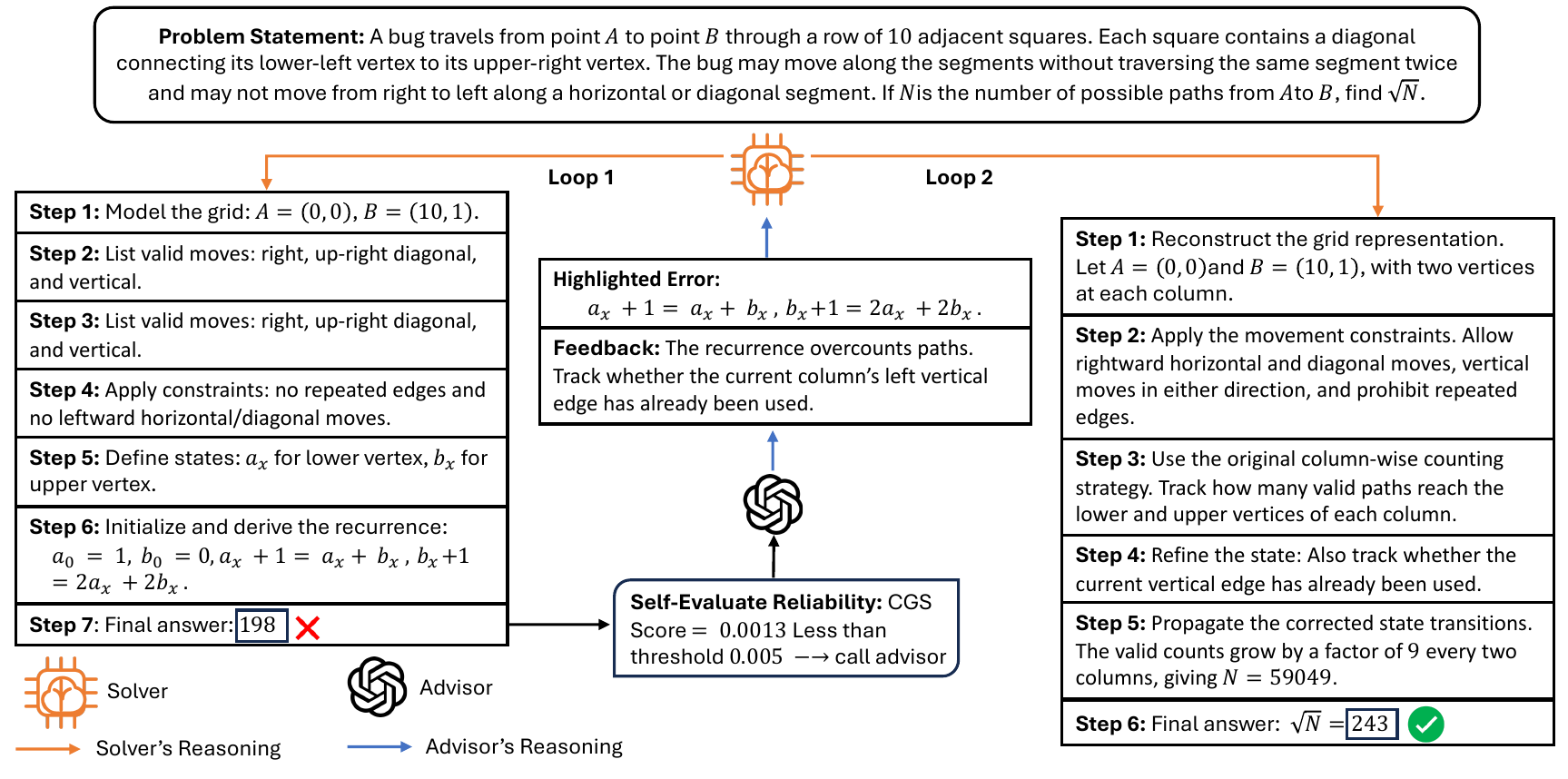}
    \caption{
    Qualitative example of SRLA self-correction on AIME 2026.
    In Loop~1, the local solver follows a plausible reasoning trajectory but
    introduces an incorrect recurrence and produces the wrong answer. Because the CGS score falls below the gating threshold, the advisor is
    invoked to identify the erroneous step and provide targeted corrective
    feedback. In Loop~2, the local solver follows the same overall reasoning strategy while incorporating the advisor's feedback at the identified failure point, leading to the correct answer $\boxed{243}$.}
    \label{fig:qualitative_math}
\end{figure}

Figure~\ref{fig:qualitative_math} illustrates a representative SRLA
self-correction example on AIME 2026. The example highlights the complete
interaction between the local solver, the CGS-based reliability gate, and the
frontier advisor.

In Loop~1, the solver follows a reasonable counting strategy but uses an incorrect recurrence and obtains $\boxed{198}$. Since its CGS score ($0.0013$) falls below the threshold ($0.005$), the advisor is invoked and points out that the recurrence overcounts paths by ignoring whether the vertical edge has already been used. In Loop~2, the solver re-solves the problem using the same overall approach while incorporating this feedback, ultimately reaching the correct answer $\boxed{243}$.

This example demonstrates the intended division of labor in SRLA: the local solver remains responsible for constructing and completing the reasoning trajectory, while the frontier model is selectively invoked when the CGS gate detects an unreliable solution. The advisor identifies the specific reasoning failure and provides corrective guidance, after which the local solver re-solves the problem while avoiding the highlighted mistake.

\end{document}